\documentclass[10pt,twocolumn,letterpaper]{article}

\usepackage[pagenumbers]{cvpr} 

\definecolor{cvprblue}{rgb}{0.21,0.49,0.74}
\usepackage[pagebackref,breaklinks,colorlinks,allcolors=cvprblue]{hyperref}

\newcommand{\del}[1]{}
\newcommand{\add}[1]{#1}

\usepackage{booktabs,multirow,makecell,graphicx}
\usepackage[table]{xcolor}
\usepackage{stfloats}
\usepackage{tabularx}   
\usepackage{amssymb}    
\usepackage{amsmath}

\usepackage{xcolor}

\def\confName{CVPR}
\def\confYear{2027}

\title{Video Diffusion Models as Critics: Learning 3D Hand Reconstruction from Unlabeled Video}

\author{Zhexin Liang \quad Yuxi Wang \quad Wenqi Ouyang \quad Xingang Pan\\
S-Lab, Nanyang Technological University\\
{\tt\small \{zhexin001,yuxi003,wenqi.ouyang,xingang.pan\}@ntu.edu.sg}\\
{\tt\small \url{https://zhexinliang.github.io/CriticHand_page/}}}

\begin{document}
\twocolumn[{%
\renewcommand\twocolumn[1][]{#1}%
\maketitle
\begin{center}
  \centering
  \vspace{-5mm}
  \captionsetup{type=figure}
  \includegraphics[width=\textwidth]{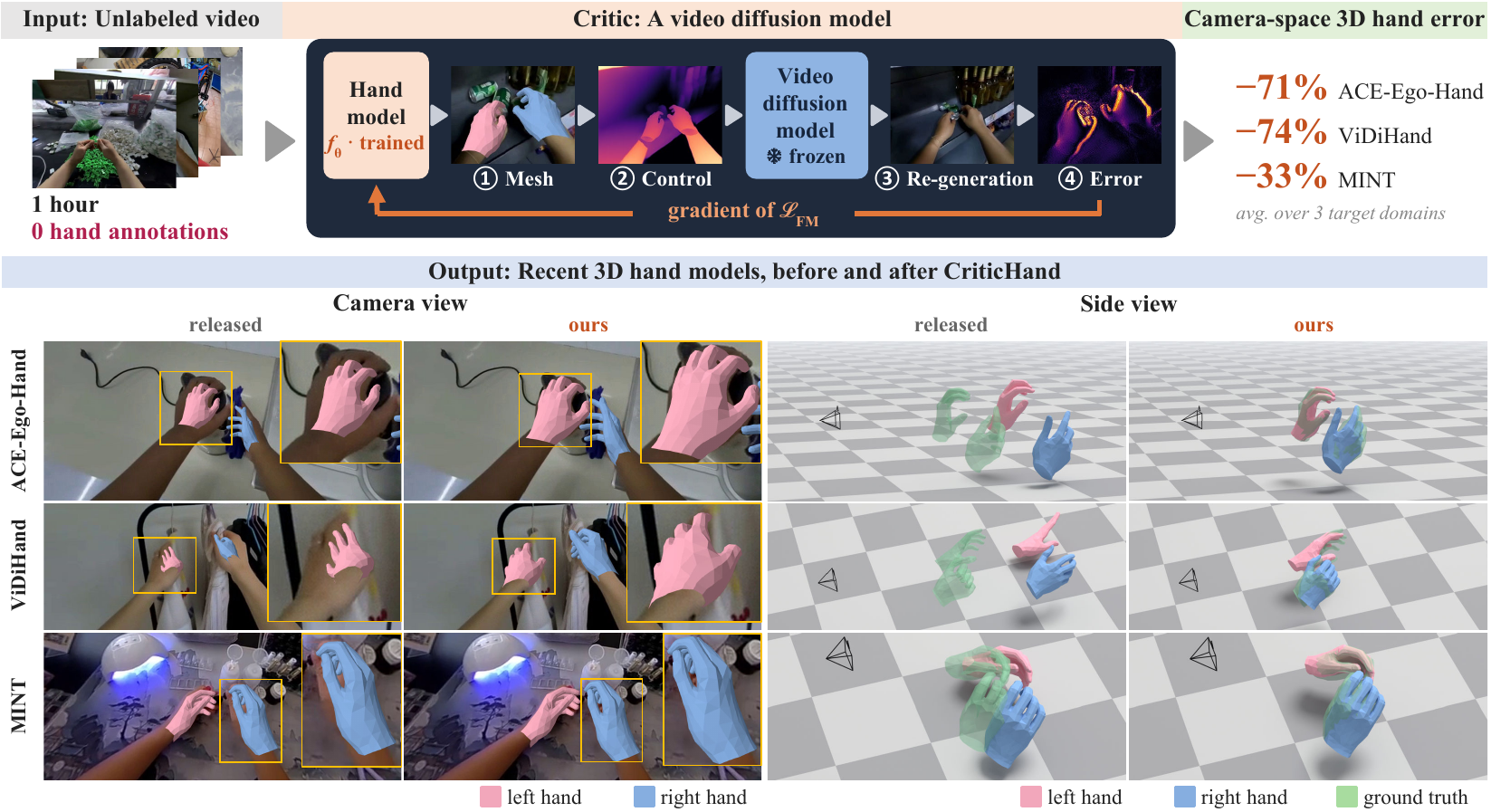}
  \vspace{-3mm}
  \caption{\textbf{CriticHand adapts 3D hand models with a frozen video diffusion model as the critic.}
\emph{Top:} with one hour of unlabeled egocentric video and no hand annotations, the hand model renders its predicted meshes into a depth control video, a frozen video diffusion model regenerates the video under this control, and the regeneration error is back-propagated into the hand model. Camera-space hand error drops by 33--74\% on average over three target domains.
\emph{Bottom:} recent 3D hand models before (released) and after adaptation (ours), in the camera view and from the side. The released models misplace the hands in space; ours align with the ground truth (green).}
\label{fig:teaser}
\end{center}%
}]
\begin{abstract}
We propose CriticHand, a method for learning 3D hand reconstruction from unlabeled video by exploiting the spatial understanding of video diffusion models. 
Existing hand reconstruction models rely heavily on large-scale datasets acquired with specialized capture systems or annotated through costly manual effort and optimization. Annotation inaccuracies and differences across capture setups can limit their generalization. We show that a frozen video diffusion model conditioned on the predicted hands can serve as a differentiable critic that is sensitive to both the 2D location and the depth of a hand: a hand at an incorrect position or depth makes the diffusion output inconsistent with the observed scene, increasing the model’s flow-matching loss on the observed video. 
Using this signal to supervise MANO parameters requires a differentiable connection between the predicted hand geometry and the video diffusion model. 
We therefore render depth maps of the predicted hand meshes, composite them with estimated scene depth, and use the resulting depth control video to condition the frozen model. Gradients
of the flow-matching loss 
then propagate through the renderer into the hand reconstruction model, enabling training without hand annotations. 
With just one hour of unlabeled egocentric video, CriticHand improves state-of-the-art off-the-shelf hand reconstruction models, reducing camera-space 3D hand error by 33--74\% and also improving performance on a domain unseen during adaptation. Joint training with labeled data from existing datasets further improves performance on the unlabeled domains while largely preserving accuracy on the labeled ones.
\end{abstract}    
\section{Introduction}
\label{sec:intro}
Recovering 3D hands from egocentric video is a building block for learning manipulation from human demonstrations~\cite{hoque2026egodex,punamiya2026egoverse} and for interaction in AR/VR~\cite{han2020megatrack,han2022umetrack}.
These applications require not only the hand's articulation but also its actual position in the camera frame.
Current models are trained with 3D labels from datasets such as ARCTIC~\cite{fan2023arctic}, H2O~\cite{kwon2021h2o}, HOT3D~\cite{banerjee2025hot3d} and OakInk2~\cite{zhan2024oakink2}. 
Each dataset relies on its own capture setup and annotation procedure, from multi-camera rigs and motion capture to manual and optimization-based fitting, making new labeled data costly to collect. 
Even EgoSuite-Open100K~\cite{egosuite2026}, with thousands of hours of egocentric video, is collected using a particular set of wearable devices. 
Increasing dataset size does not ensure coverage of the diverse camera types and configurations encountered in deployment. 
Models trained on these datasets can therefore struggle in new settings, placing hands too far from or too close to the camera and distorting their projected size (Fig.~\ref{fig:teaser}).

We therefore need supervision that works directly on the unlabeled video of a new scene, without new 3D labels, so that a model can adapt to that scene and generalize beyond it.
Existing label-free signals provide this only in part. 
2D keypoints from a detector~\cite{chen2021model} and hand masks~\cite{prakash20243d} supervise only the hand's 2D projection, which leaves its depth ambiguous; a mask, unlike keypoints, also reveals little about how the fingers are posed.
Pseudo-labels from the model itself~\cite{ohkawa2022domain,liu2021semi} can inherit its errors, and both kinds of signal degrade under the frequent occlusions of hand-object interaction.
A monocular metric-depth model~\cite{lin2025depth} supplies depth, but used alone, it moves hands toward the right distance at the cost of image alignment and articulation.
What is missing is a signal that judges the whole 3D hand, its position, depth and pose, against the observed video.

We find this signal in video diffusion models. Trained on billions of images and videos~\cite{wan2025wan}, they capture how hands look, move, and interact with objects. Their controllable variants take a control signal, such as a depth video, and generate an RGB video that follows it. If we render the predicted 3D hands into the depth video, the model's ability to reconstruct the observed RGB video provides a measure of how well the predictions agree with the observations, without any hand annotations. We thus turn a controllable video diffusion model into a differentiable critic through masked video reconstruction.
Specifically, we render predicted hand meshes into depth maps, composite them over estimated scene depth, and ask the model to reconstruct the input video from this depth control video. 
The model also receives the input RGB video, but we mask out a large region around the hands in every frame except the first, so it must rely on the control video to reconstruct them. 
Incorrect hand position or depth conflicts with the observed scene, making the masked hands harder to reconstruct and increasing the flow-matching loss: moving a hand 20\,cm toward the camera raises the loss by 78--224\% (Fig.~\ref{fig:critic}). 
The gradient of this loss flows through the renderer into any hand reconstruction model that outputs MANO parameters.

Making this critic work is non-trivial. 
At low noise levels, hands remain visible in the noisy input and the critic barely responds to the control video, so we evaluate the loss only at high noise. 
Training can also find a shortcut: if the estimated scene depth, which still contains the hands seen in the input video, is masked with the predicted silhouette before the rendered hands are composited in, the hand model can move its meshes off the hands in the video, so that their original depth stays in the composited control video for the critic to copy. 
We therefore locate the hands in each video once, before training, and remove them from the scene depth at those locations, so that the scene depth does not directly reveal the hands to the critic. If fine-tuned jointly, the critic can also adapt to wrong hands instead of correcting them. We therefore keep the critic frozen. A hand that the initial model misses is not drawn into the control video and receives no gradient from the critic, so we recover missed hands with SAM~\cite{carion2026sam}. A metric-depth prior anchors absolute scale.

Without any hand annotations, we adapt three off-the-shelf models, ACE-Ego-Hand~\cite{liu2026ace}, MINT~\cite{zhu2026mint} and ViDiHand~\cite{wang2026surprising}, using one hour of unlabeled egocentric video. 
Across three target domains, including one unseen during adaptation, CriticHand improves or matches every reported metric for all three models and reduces camera-space hand error by 33--74\%; ACE-Ego-Hand improves from 175 to 50\,mm. 
Monocular depth alignment, self-training on the same video, and the self-supervised methods S2HAND~\cite{chen2021model} and V-HPOT~\cite{mucha2026towards} all remain less accurate.
Adding our objective to supervised fine-tuning further improves the target domains while maintaining comparable accuracy on the labeled datasets. 
The gains hold on Gen-HumanEgo, recorded with a device unseen during adaptation, so the critic both adapts a model to the scene of its unlabeled video and helps it generalize beyond the scene.

Our contributions are:
\begin{itemize}
  \item \textbf{A video diffusion critic for 3D hands.} We turn a frozen video diffusion model into a differentiable critic through masked video reconstruction conditioned on rendered hand depth, enabling any feed-forward MANO-based model to learn from video without hand annotations.
  \item \textbf{What makes the critic work.} We characterize its sensitivity to hand position, depth and finger pose, show that it responds to the control only at high noise levels, and find that it works best when frozen and when hands the initial model misses are recovered.
  \item \textbf{Evidence across models and settings.} Across three state-of-the-art models and three target domains, one hour of unlabeled video reduces camera-space hand error by 33--74\%. CriticHand outperforms the evaluated label-free baselines and complements labeled supervision.
\end{itemize}

\begin{figure*}[t]
  \centering
  \vspace{-4mm}
  \includegraphics[width=0.97\textwidth]{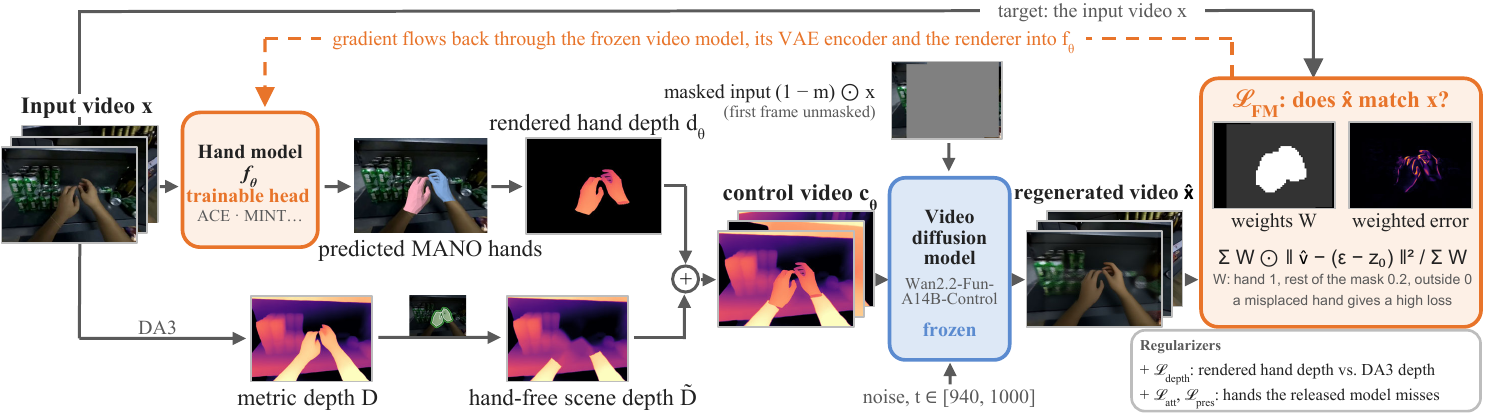}
  \caption{\textbf{Overview of CriticHand.}
  A released hand model $f_\theta$ predicts MANO hands for every frame of an unlabeled video $x$.
  We render their depth $d_\theta$ and composite it over a hand-free scene depth $\tilde{D}$,
  obtained from DA3 depth with the hands removed, to form the control video $c_\theta$.
  A frozen controllable video diffusion model regenerates the masked hand regions of $x$ under $c_\theta$.
  Its flow-matching loss $\mathcal{L}_{\mathrm{FM}}$, weighted toward the hands by $W$,
  measures whether the predicted hands are consistent with the video and is back-propagated
  through the frozen model and the renderer into the trainable head of $f_\theta$;
  $\mathcal{L}_{\mathrm{depth}}$ and the missed-hand terms $\mathcal{L}_{\mathrm{att}}$, $\mathcal{L}_{\mathrm{pres}}$ regularize training.
  Depth is color-coded, and the regeneration and error are shown in pixel space, for illustration only.}
  \label{fig:pipeline}
  \vspace{-3mm}
\end{figure*}
\section{Related work}

\label{sec:related_work}
\textbf{3D hand reconstruction.} Feed-forward models regress MANO parameters from images or video, from HaMeR~\cite{pavlakos2024reconstructing} and WiLoR~\cite{potamias2025wilor} to video and egocentric models such as HaWoR~\cite{zhang2025hawor}, ViDiHand~\cite{wang2026surprising}, MINT~\cite{zhu2026mint} and ACE-Ego-Hand~\cite{liu2026ace}. Optimization-based methods instead fit hand motion over a sequence with learned priors~\cite{duran2024hmp,yu2025dyn}, and a diffusion model trained on motion capture refines predicted motion~\cite{zhang2025diffusion}. Regressors are trained on captured 3D datasets~\cite{fan2023arctic,kwon2021h2o,banerjee2025hot3d,zhan2024oakink2}, in-the-wild 2D annotations and, increasingly, automatically generated pseudo-labels \cite{zhu2026mint}, yet their camera-space accuracy can drop in new scenes (Sec.~\ref{sec:exp}). 
Video diffusion models already serve as backbones whose features are decoded into hands~\cite{wang2026surprising,liu2026ace}; we instead use the generative objective of a frozen video diffusion model to evaluate predicted geometry and supervise the reconstruction model.

\noindent\textbf{Learning with limited 3D supervision.} One line of work reduces reliance on 3D labels by supervising with the outputs of pretrained models: 2D keypoints from off-the-shelf detectors~\cite{kulon2020weakly,chen2021model,tu2023consistent}, hand masks and grasp labels~\cite{prakash20243d}, or pseudo-depth from a monocular depth network combined with test-time optimization~\cite{mucha2026towards}. Another uses teacher networks to produce pseudo-labels for self-training, with confidence estimation or consistency constraints~\cite{ohkawa2022domain,liu2021semi,yang2021semihand}, or exploits multi-view consistency~\cite{zheng2023hamuco,liu2024single}. Others add hand-crafted anatomical and physical priors~\cite{zhang2024weakly}, pretrain on unlabeled hand images~\cite{lin2025simhand}, or reconstruct hand-object interaction per sequence without 3D annotations~\cite{fan2024hold}. Our supervision comes from a different source: a pretrained video generation model conditioned on the predicted geometry.

\noindent\textbf{Generative models as priors and critics.} Diffusion models serve as priors for 3D generation, reconstruction and editing, typically through score distillation or per-scene optimization~\cite{poole2022dreamfusion,wu2024reconfusion,wang2024diffusion}, and video diffusion models have been used to distill articulated motion for a given asset \cite{li2025articulated}. For hands, DiffHOI~\cite{ye2023diffusion} and G-HOP~\cite{ye2024g} train dedicated hand-object diffusion priors and optimize each clip, and other priors constrain object geometry or hand pose ~\cite{wang2025magichoi,suzuki2026affordance}. Diffusion-TTA~\cite{prabhudesai2023diffusion} updates a discriminative network at test time with gradients of a diffusion objective, and vision-language models have served as non-differentiable rewards for human mesh recovery \cite{shen2026vlm}.
Unlike score distillation for generation, we use the observed video as the reconstruction target, with hand geometry entering through depth conditioning. Unlike Diffusion-TTA, we train a feed-forward hand model using a frozen video critic; Masked conditioning and high-noise evaluation strengthen geometric supervision; the critic is unnecessary at inference.

\section{Methodology}
Fig.~\ref{fig:pipeline} gives an overview. We render the predicted hands into a depth control video and back-propagate the critic's reconstruction error into the hand model (Secs.~\ref{sec:control} and~\ref{sec:critic}). A few design choices keep this signal informative (Sec.~\ref{sec:informative}), and two light regularizers complete the objective (Sec.~\ref{sec:objective}).

\subsection{Problem setup}
\label{sec:setup}

Let $x \in \mathbb{R}^{T \times H' \times W' \times 3}$ be a video clip of $T$ frames with camera intrinsics $K \in \mathbb{R}^{3 \times 3}$ 
, and let $f_\theta$ be a hand reconstruction model with parameters $\theta$.
For every frame $i \in \{1, \dots, T\}$ and hand side $h \in \{\mathrm{L}, \mathrm{R}\}$, 
$f_\theta$ predicts MANO~\cite{romero2022embodied} pose $\phi_{i,h} \in \mathbb{R}^{16 \times 3}$, shape $\beta_{i,h} \in \mathbb{R}^{10}$, a camera-space translation $\tau_{i,h} \in \mathbb{R}^{3}$ and an existence probability $e_{i,h} \in [0, 1]$.
The predicted mesh in camera coordinates is
\begin{equation}
  V_{i,h} = \mathcal{M}(\phi_{i,h}, \beta_{i,h}) + \tau_{i,h},
  \label{eq:mesh}
\end{equation}
where $V_{i,h}$ denotes the mesh vertices, $\mathcal{M}$ is the MANO layer, which returns the hand mesh in a hand-centered frame, and $\tau_{i,h}$ is added to every vertex.
We initialize $f_\theta$ from its publicly released weights and update only its output head.
We consider two settings. In the \emph{label-free} setting, we adapt the model using only unlabeled video from the target domain. In the \emph{joint} setting, we additionally use labeled video from existing datasets.

\subsection{Rendering predictions into a control video}
\label{sec:control}

\paragraph{Scene depth.}
For each frame, we estimate metric depth $D$ with Depth Anything~3~\cite{lin2025depth}, using the same intrinsics $K$ as for rendering the hands, so that both depths share one metric scale.
Since real hands in $D$ would reveal their position to the critic, we remove them: pixels inside the dilated SAM~\cite{carion2026sam} hand masks are filled from the surrounding background by inpainting in inverse depth, without using forearm pixels as a source. This yields a hand-free scene depth $\tilde{D}$, computed once per clip.

\paragraph{Control video.}
We project the predicted meshes with $K$ and rasterize them with the differentiable renderer nvdiffrast~\cite{Laine2020diffrast}, obtaining the z-buffered camera-space hand depth $d_\theta$ and its binary coverage mask $b_\theta$. The hands' depth always overwrites the scene depth, even where they lie behind a scene surface, so that a misplaced hand stays visible to the critic; the composite is then antialiased:
\begin{equation}
  c_\theta = \mathcal{A}\big(b_\theta \odot N(d_\theta) + (1 - b_\theta) \odot N(\tilde{D})\big),
  \label{eq:control}
\end{equation}
where
\begin{equation}
  N(\delta) = \min\!\Big(1, \max\!\Big(0,\, 1 - \frac{\delta - p_2}{p_{85} - p_2}\Big)\Big),
  \label{eq:norm}
\end{equation}
and $\mathcal{A}$ denotes nvdiffrast's antialiasing operation, which provides gradients with respect to projected vertex positions at silhouette boundaries that the binary mask $b_\theta$ cannot provide. 
$N(\delta)$ maps depth to a grayscale image with brighter values for nearer surfaces, matching the video model's depth-control format. Its thresholds $p_2$ and $p_{85}$, the $2^{nd}$ and $85^{th}$ percentiles of the DA3 depth of the input frames, are computed once and held fixed during optimization, preventing the hand model from changing the normalization statistics.
Applying the same mapping to hand and scene depths preserves their relative depth in $c_\theta$: a hand at the wrong depth appears inconsistent with the surrounding scene.

\begin{figure*}[t]
  \centering
  \vspace{-6mm}
  \includegraphics[width=0.92\textwidth]{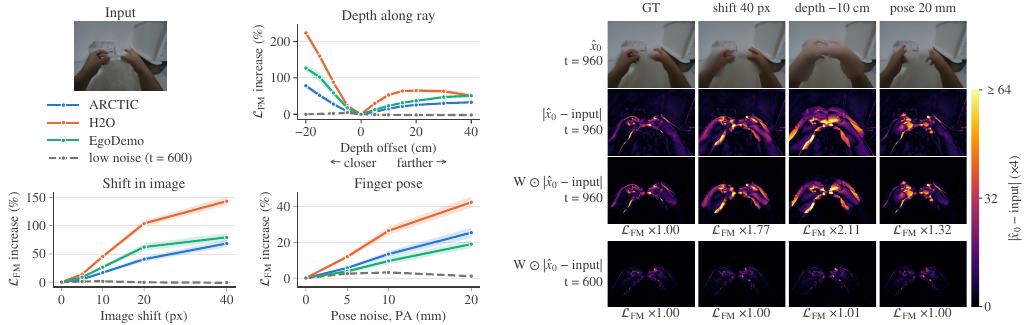}%
  \caption{\textbf{Is the critic reliable?} Left: increase in $\mathcal{L}_{\mathrm{FM}}$ when ground-truth hands are moved along the camera ray, shifted in the image, or perturbed in finger pose (ARCTIC, H2O and EgoDemo test clips, 30 each; mean $\pm$ s.e.m.). Right: single-step predictions $\hat{x}_0$ at $t{=}960$ under ground-truth and perturbed controls, with the weighted error relative to the input; numbers give $\mathcal{L}_{\mathrm{FM}}$ relative to the ground-truth control. At high noise, predictions are coarse even under ground-truth control; the useful signal is the increase in error when hands are misplaced.}
  \label{fig:critic}
  \vspace{-3mm}
\end{figure*}
\subsection{Video diffusion critic}
\label{sec:critic}

The critic solves a masked video reconstruction task whose error is low when the rendered hands agree with the video.
We use Wan2.2-Fun-A14B-Control~\cite{wan2025wan}, a depth-controllable video diffusion transformer trained with flow matching~\cite{liu2022flow,lipman2022flow}, and keep all its weights frozen.
To prevent the real hands from leaking through the visual conditioning, we define a mask $m$ that covers, in every frame but the first, the union of the SAM hand bounding boxes, each enlarged so that no real hand pixels remain visible.
Following the model's first-frame conditioning, the first frame is also excluded from the loss.
The model then has to reconstruct the clip $x$ from the visible context $(1-m)\odot x$ and the control video $c_\theta$.
Let $z_0 = E(x)$ be the VAE latent of the clip. The critic $v_\psi$ receives the noisy latent $z_t$, the encoded control $E(c_\theta)$, the mask $m$ and the encoded masked video $E((1 - m) \odot x)$, together with a fixed text prompt describing egocentric hand manipulation.
We measure the reconstruction error with the model's own flow-matching objective, weighted toward the hands:
\begin{equation}
\begin{aligned}
  z_t &= (1-\sigma_t)\, z_0 + \sigma_t\, \epsilon, \\
  \hat{v} &= v_\psi\big(z_t, t \mid E(c_\theta), m, E((1-m)\odot x)\big), \\
  \mathcal{L}_{\mathrm{FM}} &= \mathbb{E}_{t,\epsilon}\!\left[
    \frac{\sum W \odot \big\| \hat{v} - (\epsilon - z_0) \big\|^2}{\sum W}
  \right].
\end{aligned}
\label{eq:fm}
\end{equation}
The weight map $W$ is defined on latent cells: 1 on cells covering the SAM hand masks (slightly dilated to include the silhouette boundary), 0.2 on the rest of $m$, and 0 elsewhere (Fig.~\ref{fig:pipeline}). With these weights, the hands carry about half of the total weight, while the surrounding context, such as the manipulated object and the table, still informs the critic about hand size and distance.
For each clip and update, we draw one noise sample $\epsilon$ and one $t$ uniformly from the scheduler's timesteps in $[940, 1000]$. These lie above the model's expert boundary at $t = 900$, so we load only its high-noise expert. 
Gradients flow from $\mathcal{L}_{\mathrm{FM}}$ through the frozen transformer, the VAE encoder of the control video, the renderer and the MANO layer into the output head of $f_\theta$; $z_0$, $m$, $W$ and the scene depth receive no gradient. The one-step prediction $\hat{x}_0$, decoded from $z_t - \sigma_t \hat{v}$, is only for visualization and analysis (Fig.~\ref{fig:critic}), never as a training target.

\subsection{Keeping the critic signal informative}
\label{sec:informative}
The hand model is optimized against the critic, so its signal is useful only as long as $\mathcal{L}_{\mathrm{FM}}$ cannot be lowered without improving the prediction. Four choices serve this purpose.
(i)~\emph{Noise level.} At low noise the critic can read the hand position directly from $z_t$ and ignores the control, so we only use $t \geq 940$ (Sec.~\ref{sec:reliability}).
(ii)~\emph{Fixed regions.} The mask $m$, the weights $W$ and the hole in the scene depth come from SAM masks of the input frames and are fixed per clip. If the hole followed the predicted silhouette, the hand model could move its meshes off the real hands so that their depth stays in the control video for the critic to copy, as we observed in an early version. With $\mathcal{L}_{\mathrm{depth}}$, regions that follow the prediction give similar accuracy, but without it they raise the error (\cref{sec:supp_sam}), so we keep them fixed.
(iii)~\emph{Fixed gating.} The hands drawn into the control video are fixed per clip by the initial model's detections (existence above 0.5) and by the missed-hand matching of Sec.~\ref{sec:objective}, so that the hand model cannot remove a hand from the critic's view by lowering its existence; drawing both hands regardless of detection would add hands that are not in the video.
(iv)~\emph{Frozen critic.} Fine-tuning the critic jointly with the hand model would let the critic learn to accommodate wrong hands rather than push the hand model to correct them (see \cref{sec:supp_frozen}).

\subsection{Regularizers and full objective}
\label{sec:objective}

\paragraph{Depth.}
The critic constrains hands relative to the scene, and its response flattens for hands placed far behind their true position (Sec.~\ref{sec:reliability}); a direct metric anchor complements it. $\mathcal{L}_{\mathrm{depth}}$ is the mean L1 distance between the rendered hand depth $d_\theta$ and the DA3 depth $D$ over pixels covered by both the rendered mesh and the SAM mask, eroded by 3\,px to avoid mixed depths at the boundary.

\paragraph{Missed hands.}
A hand that is not drawn receives no gradient from the critic. When the initial model misses a hand that SAM finds, \ie a SAM region of at least 300\,px that none of its hands covers, we draw the corresponding hand into the control video, pull the centroid of its soft silhouette toward the centroid of that region ($\mathcal{L}_{\mathrm{att}}$), and supervise its existence probability toward 1 ($\mathcal{L}_{\mathrm{pres}}$).

\paragraph{Objective.}
The label-free objective is
\begin{equation}
  \mathcal{L} = \mathcal{L}_{\mathrm{FM}} + \lambda_{d}\,\mathcal{L}_{\mathrm{depth}} + \lambda_{a}\,\mathcal{L}_{\mathrm{att}} + \lambda_{p}\,\mathcal{L}_{\mathrm{pres}},
  \label{eq:objective}
\end{equation}
with $\lambda_d = 1$, $\lambda_a = 10$ and $\lambda_p = 0.1$. In the joint setting, each batch contains equal numbers of unlabeled clips $x \in \mathcal{U}$ and labeled clips $x' \in \mathcal{S}$, and we minimize
\begin{equation}
  \mathcal{L}_{\mathrm{joint}} = \tfrac{1}{2}\Big(\mathbb{E}_{x \in \mathcal{U}}\big[\mathcal{L}(x)\big] + \lambda_{\mathrm{GT}}\,\mathbb{E}_{x' \in \mathcal{S}}\big[\mathcal{L}_{\mathrm{GT}}(x')\big]\Big),
  \label{eq:joint}
\end{equation}
where $\mathcal{L}_{\mathrm{GT}}$ combines L1 losses on camera-space and wrist-relative joints with reprojection loss and existence losses.

\definecolor{oursbg}{RGB}{220,239,214}
\newcommand{\ours}{\rowcolor{oursbg}}

\begin{table*}[t]
\centering
\vspace{-5mm}
\caption{\textbf{Label-free adaptation}, mean over the three target domains ($^{\dagger}$Gen-HumanEgo: unseen device and domain). Each model is adapted from released weights with the same hour of unlabeled EgoDemo video; S2HAND and V-HPOT are complete self-supervised methods (Retrained: trained with their own objectives on the same unlabeled video). Errors in mm, 2D error in px, jitter in mm/frame$^2$; $^{*}$ penalizes missed hands. Per-domain results in \cref{tab:supp_tab1_domains}.}
\vspace{-3mm}
\label{tab:labelfree}
\small 
\setlength{\tabcolsep}{3pt}
\resizebox{\textwidth}{!}{%
\begin{tabular}{ll c c cc cc c}
\toprule
& & Detection & Image & \multicolumn{2}{c}{Camera space} & \multicolumn{2}{c}{Hand pose} & Temporal \\
\cmidrule(lr){3-3}\cmidrule(lr){4-4}\cmidrule(lr){5-6}\cmidrule(lr){7-8}\cmidrule(lr){9-9}
Model & Adaptation & F1 & 2D error$^{*}$ {\scriptsize(px)} & MPJPE$^{*}$ {\scriptsize(mm)} & Root depth {\scriptsize(mm)} & Wrist-aligned MPJPE$^{*}$ {\scriptsize(mm)} & PA-MPJPE$^{*}$ {\scriptsize(mm)} & Jitter {\scriptsize(mm/f$^2$)} \\
\midrule
\multirow{2}{*}{S2HAND~\cite{chen2021model}}
  & Released & 0.977 & 24.32 & 252.17 & 208.40 & 64.48 & 15.19 & 43.91 \\
  & Retrained & 0.978 & 14.15 & 84.16 & 63.47 & 32.56 & 12.95 & 26.13 \\
\midrule
\multirow{2}{*}{V-HPOT~\cite{mucha2026towards}}
  & Released & 0.966 & 17.29 & 99.70 & 68.65 & 35.48 & 13.31 & 12.51 \\
  & Retrained & 0.974 & 15.51 & 68.91 & 44.26 & 31.22 & 12.60 & 9.79\\
\midrule
\multirow{2}{*}{ViDiHand~\cite{wang2026surprising}}
  & Released & 0.918 & 28.55 & 235.05 & 204.09 & 40.45 & 15.24 & 9.09 \\
  & \cellcolor{oursbg}CriticHand (ours) & \cellcolor{oursbg}\textbf{0.989} & \cellcolor{oursbg}\textbf{14.56} & \cellcolor{oursbg}\textbf{62.15} & \cellcolor{oursbg}\textbf{44.58} & \cellcolor{oursbg}\textbf{30.00} & \cellcolor{oursbg}\textbf{10.42} & \cellcolor{oursbg}\textbf{8.02} \\
\midrule
\multirow{2}{*}{MINT~\cite{zhu2026mint}}
  & Released & 0.998 & 9.16 & 56.77 & 39.75 & 23.26 & 7.91 & 8.17 \\
  & \cellcolor{oursbg}CriticHand (ours) & \cellcolor{oursbg}0.998 & \cellcolor{oursbg}\textbf{8.69} & \cellcolor{oursbg}\textbf{38.19} & \cellcolor{oursbg}\textbf{32.27} & \cellcolor{oursbg}\textbf{22.90} & \cellcolor{oursbg}7.91 & \cellcolor{oursbg}\textbf{7.72} \\
\midrule
\multirow{2}{*}{ACE-Ego-Hand~\cite{liu2026ace}}
  & Released & 0.998 & 10.53 & 175.06 & 151.62 & 21.15 & 8.90 & 2.45 \\
  & \cellcolor{oursbg}CriticHand (ours) & \cellcolor{oursbg}0.998 & \cellcolor{oursbg}\textbf{9.14} & \cellcolor{oursbg}\textbf{50.08} & \cellcolor{oursbg}\textbf{39.73} & \cellcolor{oursbg}\textbf{20.12} & \cellcolor{oursbg}\textbf{8.84} & \cellcolor{oursbg}\textbf{1.79} \\
\bottomrule
\end{tabular}}
\end{table*}

\begin{figure*}[t]
  \centering
  \vspace{-3mm}
  \includegraphics[width=\textwidth]{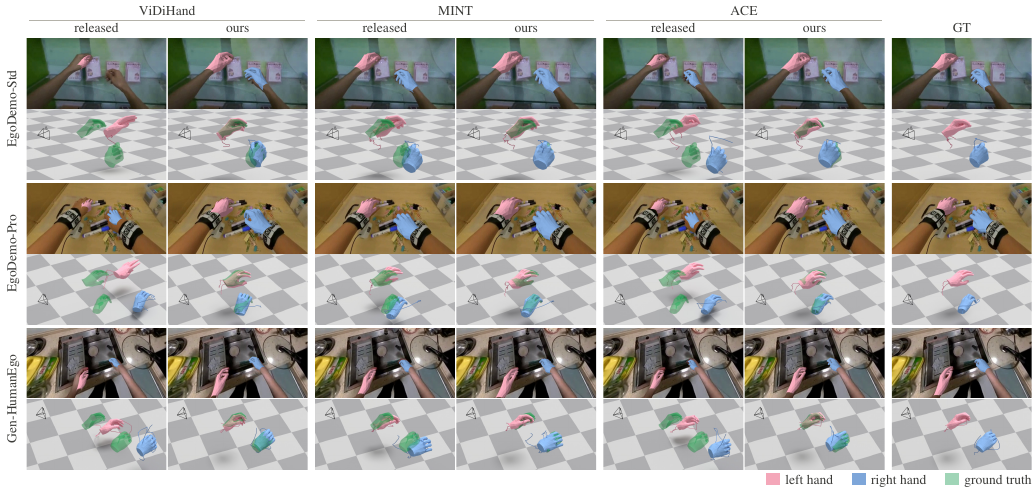}%
  \vspace{-2mm}
  \caption{\textbf{Qualitative results} on held-out clips of EgoDemo-Std, EgoDemo-Pro and the unseen Gen-HumanEgo.
  For each clip, the first row shows the predicted hands in the camera view and the second a side view,
  in which the ground truth is overlaid in green.
  The released models place the hands too far from the camera;
  after adaptation, the hands of all three models align with the ground truth in depth.
  CriticHand also recovers hands that the released ViDiHand misses (EgoDemo-Std).}
  \label{fig:qual}
  \vspace{-4mm}
\end{figure*}
\section{Experiments}
\label{sec:exp}
\begin{table*}[t]
\vspace{-4mm}
\centering
\caption{\textbf{Joint training with labeled data.} \emph{GT only}: supervised fine-tuning on 3.5\,h of labeled clips; \emph{Ours}: the same plus our objective on one hour of unlabeled EgoDemo video ($\lambda_{\mathrm{GT}}{=}1$; gray rows: lower $\lambda_{\mathrm{GT}}$). Metrics are defined as in Tab.~\ref{tab:labelfree}, and the full metrics are in \cref{tab:supp_tab2_labeled,tab:supp_tab2_target}.}
\label{tab:joint}
\vspace{-2mm}
\footnotesize
\setlength{\tabcolsep}{3pt}
\resizebox{\textwidth}{!}{%
\begin{tabular}{ll ccccc ccccc}
\toprule
& & \multicolumn{5}{c}{Labeled datasets (on par or better)} & \multicolumn{5}{c}{Target domains (improve)} \\
& & \multicolumn{5}{c}{\scriptsize mean of ARCTIC, H2O, HOT3D, OakInk2} & \multicolumn{5}{c}{\scriptsize mean of EgoDemo-Std, -Pro, Gen-HumanEgo$^{\dagger}$} \\
\cmidrule(lr){3-7}\cmidrule(lr){8-12}
Model & Training & F1 $\uparrow$ & MPJPE$^{*}$ $\downarrow$ & Root depth $\downarrow$ & PA-MPJPE$^{*}$ $\downarrow$ & \phantom{$\downarrow$\,}Jitter\,$\downarrow$ & F1 $\uparrow$ & MPJPE$^{*}$ $\downarrow$ & Root depth $\downarrow$ & PA-MPJPE$^{*}$ $\downarrow$ & \phantom{$\downarrow$\,}Jitter\,$\downarrow$ \\
\midrule
\multirow{3}{*}{ViDiHand~\cite{wang2026surprising}} & Released & 0.873 & 112.38 & 56.68 & 16.66 & 6.74 & 0.918 & 235.05 & 204.09 & 15.24 & 9.09 \\
 & GT only & 0.927 & 57.21 & 36.46 & 9.76 & 6.90 & 0.942 & 166.67 & 139.61 & 11.57 & 9.81 \\
 & \cellcolor{oursbg}Ours & \cellcolor{oursbg}0.935 & \cellcolor{oursbg}55.61 & \cellcolor{oursbg}35.51 & \cellcolor{oursbg}9.70 & \cellcolor{oursbg}6.79 & \cellcolor{oursbg}\textbf{0.977} & \cellcolor{oursbg}\textbf{82.54} & \cellcolor{oursbg}\textbf{60.41} & \cellcolor{oursbg}\textbf{10.14} & \cellcolor{oursbg}\textbf{8.92} \\
\midrule
\multirow{3}{*}{MINT~\cite{zhu2026mint}} & Released & 0.979 & 71.26 & 43.74 & 9.80 & 10.40 & 0.998 & 56.77 & 39.75 & 7.91 & 8.17 \\
 & GT only & 0.979 & 57.54 & 40.54 & 9.67 & 10.06 & 0.998 & 41.34 & 31.54 & \textbf{7.80} & 8.01 \\
 & \cellcolor{oursbg}Ours & \cellcolor{oursbg}0.979 & \cellcolor{oursbg}58.08 & \cellcolor{oursbg}41.64 & \cellcolor{oursbg}9.68 & \cellcolor{oursbg}10.03 & \cellcolor{oursbg}0.998 & \cellcolor{oursbg}\textbf{39.32} & \cellcolor{oursbg}\textbf{30.16} & \cellcolor{oursbg}7.81 & \cellcolor{oursbg}\textbf{7.98} \\
\midrule
\multirow{5}{*}{ACE-Ego-Hand~\cite{liu2026ace}} & Released & 0.993 & 31.51 & 20.14 & 6.44 & 2.03 & 0.998 & 175.06 & 151.62 & 8.90 & 2.45 \\
 & GT only & 0.999 & 22.31 & 15.18 & 5.75 & 2.20 & 0.998 & 157.65 & 136.59 & 8.86 & 2.43 \\
 & \cellcolor{oursbg}Ours ($\lambda_{\mathrm{GT}}{=}1$) & \cellcolor{oursbg}0.999 & \cellcolor{oursbg}20.60 & \cellcolor{oursbg}13.71 & \cellcolor{oursbg}5.78 & \cellcolor{oursbg}2.19 & \cellcolor{oursbg}0.998 & \cellcolor{oursbg}\textbf{91.84} & \cellcolor{oursbg}\textbf{75.98} & \cellcolor{oursbg}\textbf{8.84} & \cellcolor{oursbg}\textbf{2.15} \\
 & \textcolor{gray}{$\lambda_{\mathrm{GT}}{=}0.3$} & \textcolor{gray}{0.998} & \textcolor{gray}{20.26} & \textcolor{gray}{14.11} & \textcolor{gray}{5.84} & \textcolor{gray}{2.18} & \textcolor{gray}{0.998} & \textcolor{gray}{67.04} & \textcolor{gray}{53.80} & \textcolor{gray}{8.87} & \textcolor{gray}{2.01} \\
 & \textcolor{gray}{$\lambda_{\mathrm{GT}}{=}0.1$} & \textcolor{gray}{0.998} & \textcolor{gray}{23.27} & \textcolor{gray}{18.24} & \textcolor{gray}{5.95} & \textcolor{gray}{2.11} & \textcolor{gray}{0.998} & \textcolor{gray}{57.66} & \textcolor{gray}{46.20} & \textcolor{gray}{8.87} & \textcolor{gray}{1.91} \\
\bottomrule
\end{tabular}}
\vspace{-3mm}
\end{table*}
\subsection{Setup}
\label{sec:setup_exp}

\paragraph{Data.}
We use 7 public egocentric datasets, filtered for annotation quality and processed into 81-frame clips with fixed splits.
Three serve as target domains, whose 3D hand annotations are used only for evaluation: EgoDemo-Std and EgoDemo-Pro, drawn from EgoSuite-Open100K~\cite{egosuite2026}, which we split by recording into training and test sets and use only as unlabeled video for training, and Gen-HumanEgo~\cite{genhumanego}, which is held out during adaptation. EgoDemo thus measures adaptation to the domain of the unlabeled video, and Gen-HumanEgo, recorded with a different wide-angle camera, measures generalization to an unseen device.
For the joint setting, the other four datasets provide labeled training data: ARCTIC~\cite{fan2023arctic}, H2O~\cite{kwon2021h2o}, HOT3D~\cite{banerjee2025hot3d} and OakInk2~\cite{zhan2024oakink2}. We use the camera intrinsics provided with each dataset. Label-free training uses only one hour of EgoDemo video, randomly sampled from the 26.1\,h EgoDemo training pool; no test recording appears in any training set. In the joint setting, 3.5\,h of labeled clips are drawn from the training splits of the four annotated datasets. The three target-domain test sets total 4.29\,h.

\paragraph{Models.}
We evaluated a range of recent released 3D hand reconstruction models on our test splits and adapt the two most accurate, ACE-Ego-Hand~\cite{liu2026ace} and MINT~\cite{zhu2026mint} (full comparison in \cref{sec:supp_released}). We also adapt the recent ViDiHand~\cite{wang2026surprising} to test recovering missed hands. For all models, we evaluate joints derived from the predicted MANO meshes.

\paragraph{Implementation.}
We update only the output heads (the projector of ACE-Ego-Hand, the hand and presence heads of MINT and the projection head of ViDiHand); backbones stay frozen. 
We train with AdamW~\cite{loshchilov2019adamw} at a constant learning rate of $3\times10^{-6}$ without weight decay, clip gradient norm to 1, and run 400 updates at $608\times480$ resolution. Each batch contains 12 unlabeled clips, plus 12 labeled clips in the joint setting.
One run takes about one day on a single H200 GPU. We report the final checkpoint without model selection. The dilation of all masks and further details are in \cref{sec:supp_method}.

\paragraph{Metrics.}
Predicted hands are matched to ground-truth hands by 2D overlap and handedness. A missed hand is replaced by the mean MANO hand with its wrist at 0.5\,m depth on the ray through the image center, so that errors on missed hands are penalized rather than ignored (marked with an asterisk). We report F1 score of hand detection, 2D keypoint error, camera-space MPJPE, root depth error of matched hands, wrist-aligned MPJPE and PA-MPJPE, and jitter, the mean acceleration of the predicted joints, which measures smoothness rather than accuracy.
Main tables average results over the three target domains; per-domain results and metric definitions are in \cref{sec:supp_perdomain,sec:supp_metrics}.

\paragraph{Baselines.}
We compare with two self-supervised methods that use 2D keypoints, each with its own network and objectives.
\emph{S2HAND}~\cite{chen2021model} fits 2D keypoints from an off-the-shelf detector; we retrain it on our unlabeled video from its released FreiHAND weights. \emph{V-HPOT}~\cite{mucha2026towards} adapts an egocentric keypoint estimator by test-time optimization; starting from its released HOT3D weights, 
we adapt it on our unlabeled video with its own objective for 25 updates and then freeze it; this is the strongest of the settings we tried (\cref{tab:supp_vhpot}).
To test whether our critic is needed, we further replace it with the other signals, reported with the ablations (Tab.~\ref{tab:ablation}): monocular depth, the released model's own predictions and 2D silhouettes. \emph{DA3 alignment} translates each released hand along the ray through its wrist so that its median rendered depth matches the DA3 depth inside the SAM mask, without any training. \emph{Self-training} replaces $\mathcal{L}_{\mathrm{FM}}$ with a loss on the joints of the frozen released model; to make it as strong as possible, we keep only hands whose silhouette agrees with SAM and shift them along the camera ray to match DA3 depth~\cite{ohkawa2022domain,liu2021semi}. \emph{2D masks} replaces $\mathcal{L}_{\mathrm{FM}}$ with a soft-IoU loss between the rendered silhouette and SAM masks~\cite{prakash20243d}. Self-training and 2D masks keep our data, schedule and regularizers.

\subsection{Is the video model a reliable critic?}
\label{sec:reliability}

We first show that $\mathcal{L}_{\mathrm{FM}}$ prefers correct hands. As shown in Fig.~\ref{fig:critic}, on 30 clips each from ARCTIC, H2O and the EgoDemo test split, we render the ground-truth meshes into the control video, perturb them along the camera ray, in the image plane or in finger articulation, and evaluate $\mathcal{L}_{\mathrm{FM}}$ under fixed noise. At high noise ($t \in [940,1000]$), the loss increases under every perturbation: moving the hands 20\,cm closer raises it by 78--224\% across datasets, a 40\,px shift by 69--144\% and 20\,mm of articulation noise by 19--42\% (Fig.~\ref{fig:critic}, left). The critic thus responds to all three perturbations, most strongly to where the hand is and, to a lesser but still clear degree, to how its fingers are posed; the error concentrates around the misplaced hand (Fig.~\ref{fig:critic}, right). At low noise ($t = 600$) all changes stay within $\pm$5\%: the hands can be read from $z_t$ and the control is ignored, which is why we train with $t \in [940, 1000]$. Hands moved farther are penalized less, and beyond 20\,cm the loss stops growing, which motivates $\mathcal{L}_{\mathrm{depth}}$ (Sec.~\ref{sec:objective}; ablated in Sec.~\ref{sec:ablation}).
\begin{table*}[t]
\centering
\vspace{-4mm}
\caption{\textbf{Ablation} on ACE-Ego-Hand, label-free, averaged over the three target domains. (a)--(c) remove or replace the critic, (d)--(f) ablate regularizers. \emph{DA3 alignment} moves each released hand along its ray to the DA3 depth, without training. Metrics are defined as in Tab.~\ref{tab:labelfree}.}
\label{tab:ablation}
\footnotesize
\setlength{\tabcolsep}{3pt}
\resizebox{\textwidth}{!}{%
\begin{tabular}{l ccc c c cc cc c}
\toprule
& \multicolumn{3}{c}{Training terms} & Detection & Image & \multicolumn{2}{c}{Camera space} & \multicolumn{2}{c}{Hand pose} & Temporal \\
\cmidrule(lr){2-4}\cmidrule(lr){5-5}\cmidrule(lr){6-6}\cmidrule(lr){7-8}\cmidrule(lr){9-10}\cmidrule(lr){11-11}
Variant & Critic loss & $\mathcal{L}_{\mathrm{depth}}$ & $\mathcal{L}_{\mathrm{att}}$, $\mathcal{L}_{\mathrm{pres}}$ & F1 & 2D error$^{*}$ & MPJPE$^{*}$ & Root depth & Wrist-aligned MPJPE$^{*}$ & PA-MPJPE$^{*}$ & Jitter \\
\midrule
Released & \multicolumn{3}{c}{\emph{no training}} & 0.998 & 10.53 & 175.06 & 151.62 & 21.15 & 8.90 & 2.45 \\
DA3 alignment & \multicolumn{3}{c}{\emph{no training}} & 0.998 & 18.28 & 85.58 & 65.86 & 21.15 & 8.90 & 8.13 \\
\midrule
(a) & -- & $\checkmark$ & $\checkmark$ & 0.998 & 20.51 & 60.73 & 40.56 & 30.24 & 12.91 & \textbf{1.77} \\
(b) & self-training & $\checkmark$ & $\checkmark$ & 0.998 & 13.80 & 58.93 & 44.24 & 20.93 & 8.96 & 1.92 \\
(c) & 2D masks & $\checkmark$ & $\checkmark$ & 0.998 & 10.40 & 57.25 & 41.01 & 29.05 & 9.80 & 1.90 \\
\midrule
(d) & $\mathcal{L}_{\mathrm{FM}}$ & -- & -- & 0.996 & 9.70 & 62.78 & 50.44 & 21.96 & 9.16 & 2.02 \\
(e) & $\mathcal{L}_{\mathrm{FM}}$ & -- & $\checkmark$ & 0.998 & \textbf{8.98} & 66.98 & 55.27 & 21.39 & 8.89 & 2.04 \\
(f) & $\mathcal{L}_{\mathrm{FM}}$ & $\checkmark$ & -- & 0.990 & 10.89 & 54.26 & 40.59 & 21.68 & 9.48 & \textbf{1.77} \\
\midrule
\rowcolor{oursbg} Full (CriticHand) & $\mathcal{L}_{\mathrm{FM}}$ & $\checkmark$ & $\checkmark$ & 0.998 & 9.14 & \textbf{50.08} & \textbf{39.73} & \textbf{20.12} & \textbf{8.84} & 1.79 \\
\bottomrule
\end{tabular}}
\end{table*}

\begin{figure*}[t]
  \centering
  \vspace{-3mm}
  \includegraphics[width=\textwidth]{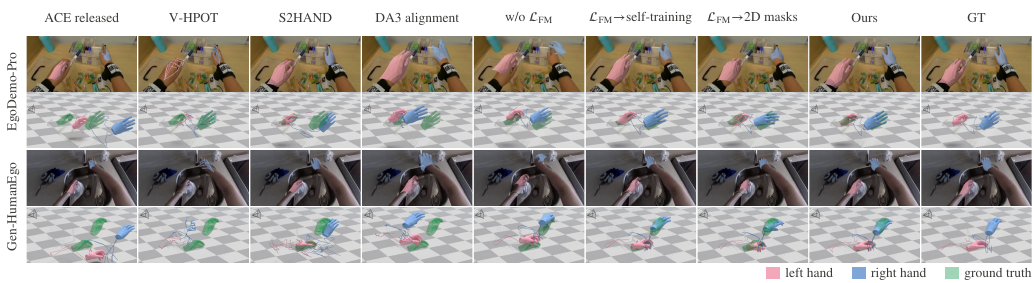}%
  \vspace{-2mm}
  \caption{\textbf{Comparison with baselines} on ACE-Ego-Hand, for a held-out clip of EgoDemo-Pro (top) and of the unseen Gen-HumanEgo (bottom)\add{; layout as in Fig.~\ref{fig:qual}}.
  The released ACE-Ego-Hand and, to a lesser extent, S2HAND place the hands too far from the camera; V-HPOT places the left hand too far on EgoDemo-Pro, and on Gen-HumanEgo it misses the left hand and places the right one too close.
  DA3 alignment moves the hands along the camera ray but leaves them at the wrong size in the image;
  without $\mathcal{L}_{\mathrm{FM}}$ the hands drift and deform;
  self-training and 2D masks come closer but remain offset in the side view.
  V-HPOT predicts keypoints only and is shown as a skeleton.}
  \label{fig:baselines}
  \vspace{-4mm}
\end{figure*}

\subsection{Label-free adaptation}
\label{sec:labelfree}

Tab.~\ref{tab:labelfree} reports means over the three target domains. CriticHand improves or matches every metric of all three models. The camera-space MPJPE drops by 74\%, 71\% and 33\% for ViDiHand, ACE-Ego-Hand and MINT, with matching drops in root depth error, 
and the gains hold on Gen-HumanEgo, held out during adaptation, demonstrating generalization to an unseen device (\cref{tab:supp_tab1_domains}).
The 2D and wrist-aligned errors decrease as well, consistent with the critic's sensitivity to hand position and pose (Sec.~\ref{sec:reliability}); jitter decreases although no temporal term is used, and ViDiHand misses fewer hands.

\paragraph{Comparison with baselines.}
CriticHand outperforms all baselines (Tabs.~\ref{tab:labelfree} and~\ref{tab:ablation}, Fig.~\ref{fig:baselines}). The two complete self-supervised methods, S2HAND and V-HPOT, remain less accurate in camera space than all three adapted models, even though 
both are adapted on our unlabeled video; for V-HPOT, we report the best-performing setting among those tested (\cref{tab:supp_vhpot}).
On ACE-Ego-Hand, none of the baselines built on our pipeline reaches CriticHand in camera space, and each degrades another aspect of the prediction: DA3 alignment and self-training raise the 2D error, and 2D masks distort the fingers, increasing wrist-aligned error. In Fig.~\ref{fig:baselines}, CriticHand places the hands closest to the ground truth in both views.

\begin{figure}[t]
  \centering
  \includegraphics[width=\columnwidth]{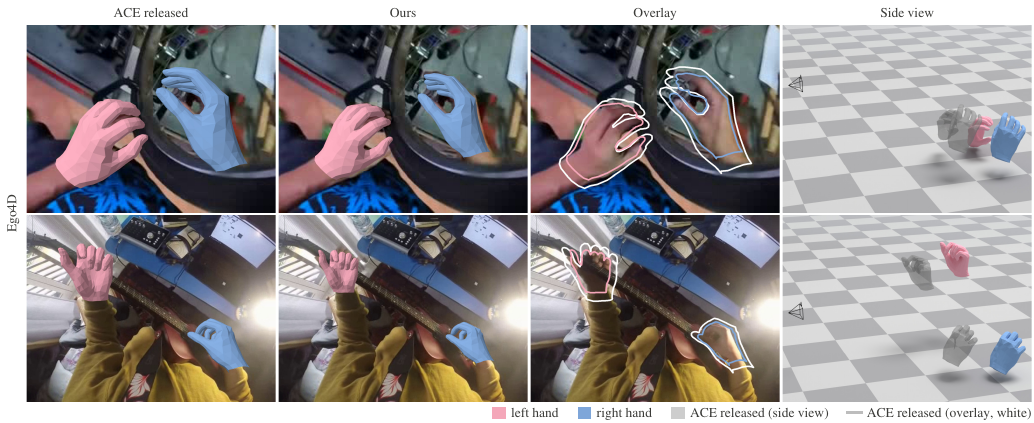}%
  \vspace{-2mm}
  \caption{\textbf{Ego4D videos (no label at all)}.
  Left: silhouettes of ACE released (white) and CriticHand (color) over the input frame;
  right: side view, ACE released in gray. CriticHand moves the hands farther from the camera so that they match the image.
  No ground truth; intrinsics from DA3, fisheye distortion not modeled.}
  \label{fig:ego4d}
  \vspace{-5mm}
\end{figure}

\paragraph{Qualitative results.}
In Fig.~\ref{fig:qual}, CriticHand corrects the released models' overly distant hand predictions and recovers hands missed by ViDiHand. The critic does not simply pull hands closer but moves them toward the depth that is consistent with the scene, in either direction. To show this, we also adapt ACE-Ego-Hand on 34 unlabeled Ego4D videos (1.2\,h)~\cite{grauman2022ego4d} with the same hyper-parameters and DA3-estimated intrinsics. There, the released model places the hands too close and CriticHand moves them farther until their silhouettes match the image (Fig.~\ref{fig:ego4d}). Since Ego4D provides no 3D annotations, we show only examples; videos are on our \href{https://zhexinliang.github.io/CriticHand_page/}{project page}.

\subsection{Joint training with labeled data}
\label{sec:joint}

When labeled data are available, we combine our objective on unlabeled EgoDemo clips with supervised fine-tuning on four annotated datasets used in ACE-Ego-Hand's original training (Eq.~\ref{eq:joint}). We compare with \emph{GT only}, which fine-tunes with $\mathcal{L}_{\mathrm{GT}}$ alone on the same clips (Tab.~\ref{tab:joint}).
With $\lambda_{\mathrm{GT}} = 1$, adding our objective improves every error metric of ACE-Ego-Hand and ViDiHand on the target domains, most strongly the camera-space and root depth errors, and ViDiHand recovers more of the hands it missed; on the labeled datasets, both models are on par with or better than GT only. For MINT, whose supervised model already transfers well, our objective further lowers the camera-space and root depth errors on the target domains and stays within about 1\,mm of GT only on the labeled datasets.
The gain on the target domains is limited at $\lambda_{\mathrm{GT}} = 1$, where the supervised gradient is about 9$\times$ larger than that of the label-free objective. Lowering $\lambda_{\mathrm{GT}}$ to 0.3 and 0.1 (gray rows) brings ACE-Ego-Hand closer to its label-free result at a small cost on the labeled datasets. Our objective thus complements labeled data rather than competing with it.

\subsection{Ablation Studies}
\label{sec:ablation}

Tab.~\ref{tab:ablation} evaluates the contribution of each objective term on ACE-Ego-Hand. The full objective achieves the lowest camera-space, root-depth and articulation errors.
Variants (a) and (d) together show that the critic is both necessary and the main source of supervision. 
Without the critic (a), camera-space error is only about 10\,mm higher than that of the full model, yet the 2D error more than doubles and the wrist-aligned error increases by 50\%, since the regularizers alone do not sufficiently constrain hand shape and position to match the video. Replacing the critic with other signals also fails to close the gap (b, c).
In contrast, the critic alone (d) already reduces the camera-space error from 175.06 to 62.78\,mm while keeping the 2D and articulation errors close to those of the full model. 
Removing $\mathcal{L}_{\mathrm{depth}}$ (e) reveals the only trade-off, between image alignment and metric depth: without a metric anchor, the hands follow the critic's judgment of image consistency more closely, so the 2D error decreases slightly (8.98 \vs 9.14\,px), but the root-depth error clearly increases (55.27 \vs 39.73\,mm). 
This supports the role of $\mathcal{L}_{\mathrm{depth}}$ as a metric anchor, which also compensates for the critic's weak response to hands placed too far from the camera (Sec.~\ref{sec:reliability}). 
Removing $\mathcal{L}_{\mathrm{att}}$ and $\mathcal{L}_{\mathrm{pres}}$ together (f) lowers F1 and increases the camera-space error, since no other term then raises the existence probability of missed hands.

\paragraph{Limitations.}
Training requires a 14B-parameter critic and about 1 GPU-day per run, although the critic is not needed at inference.
Hands missed by the initial model are found with SAM, and absolute depth relies on the monocular depth prior of DA3; errors of either propagate into training.
The regions where the critic looks need not come from SAM: taking them from the predicted hands, of the initial model or of the current model at every step, gives similar accuracy (\cref{sec:supp_sam}).
See \cref{sec:supp_limitations} for more discussion.
\section{Conclusion}
\label{sec:conclusion}
We presented CriticHand, which adapts released 3D hand models to new egocentric data using only unlabeled video.
A frozen video diffusion model reconstructs the masked regions conditioned on the predicted hands, and its reconstruction error is backpropagated to the hand model.
This signal requires no annotations and supervises the 3D position and finger pose of hands, which 2D masks and keypoints alone leave ambiguous. 
CriticHand improves state-of-the-art models on target domains, including an unseen device, and further improves supervised fine-tuning while maintaining comparable accuracy on labeled datasets.
The critic is used only during training, so inference cost is unchanged; future work includes a lighter critic to reduce training cost.
Broadly, any prediction that can be rendered into a control signal of a video model could be supervised this way.

\section*{LLM Usage Statement}
We used ChatGPT (OpenAI) and Claude (Anthropic) to assist with language editing of the manuscript, including grammar correction and improvements to clarity and phrasing. We also used Claude (Anthropic) to assist with code implementation. All AI-assisted text and code were reviewed and revised by the authors. The authors take full responsibility for the final manuscript, implementation, and reported results.
{
    \small
    \bibliographystyle{ieeenat_fullname}
    \bibliography{suppl}
}

\clearpage

\renewcommand{\thetable}{S\arabic{table}}
\renewcommand{\thefigure}{S\arabic{figure}}
\setcounter{table}{0}
\setcounter{figure}{0}
\renewcommand{\maketitlesupplementary}{\newpage\twocolumn[\centering\vspace*{1.5em}\Large\textbf{\thetitle}\\\vspace{0.6em}Supplementary Material\\\vspace{2.2em}]}
\maketitlesupplementary
\begin{figure*}[t]
\centering
\includegraphics[width=\textwidth,height=0.6\textheight,keepaspectratio]{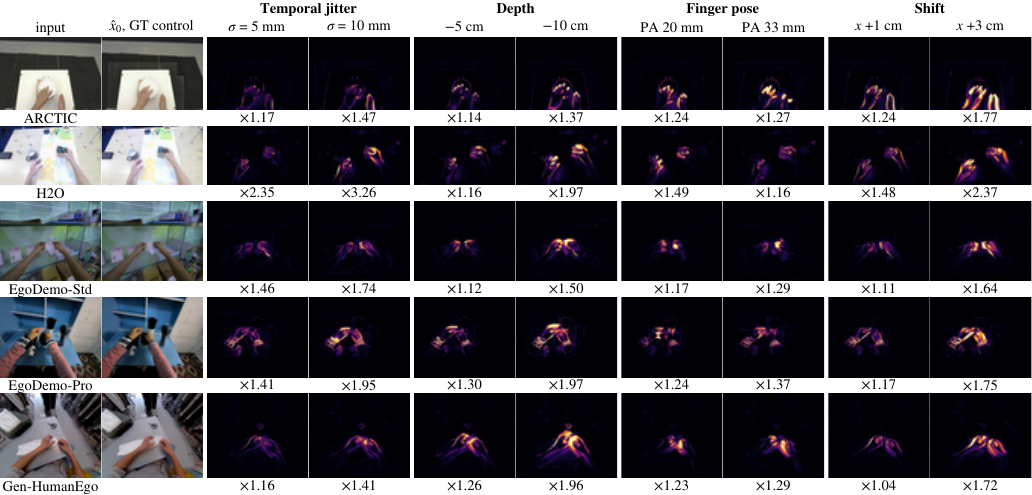}
\caption{\textbf{Critic response on five datasets} ($t = 960$; one test clip each from ARCTIC~\cite{fan2023arctic}, H2O~\cite{kwon2021h2o}, EgoDemo-Std, EgoDemo-Pro~\cite{egosuite2026} and Gen-HumanEgo~\cite{genhumanego}). Columns: input frame, $\hat{x}_0$ under the ground-truth control (green: ground-truth silhouette), and $|\hat{x}_0(\mathrm{GT}) - \hat{x}_0(\mathrm{perturbed})|$ for depth ($-5$/$-10$\,cm), temporal jitter ($\sigma = 5$/$10$\,mm), finger pose (PA 20/33\,mm) and image-plane shift ($x{+}1$/$+3$\,cm). Numbers: $\mathcal{L}_{\mathrm{FM}}$ relative to the ground-truth control; all exceed 1 (1.04--3.26), and the differences concentrate on the hands.}
\label{fig:supp_perturb}
\end{figure*}

\captionsetup[table]{skip=3pt} 
\rowcolors{1}{white}{white} 
\providecolor{oursbg}{RGB}{220,239,214} 
\providecommand{\Lfm}{\mathcal{L}_{\mathrm{FM}}}
\providecommand{\Ldepth}{\mathcal{L}_{\mathrm{depth}}}
\providecommand{\Latt}{\mathcal{L}_{\mathrm{att}}}
\providecommand{\Lpres}{\mathcal{L}_{\mathrm{pres}}}
\providecommand{\Lgt}{\mathcal{L}_{\mathrm{GT}}}
\providecommand{\lgt}{\lambda_{\mathrm{GT}}}

\renewcommand{\thesection}{\Alph{section}}
\renewcommand{\theHsection}{supp.\Alph{section}}
\setcounter{section}{0}

\section{Critic reliability}
\label{sec:supp_reliability}

\subsection{Critic response to perturbations}
\label{sec:supp_fig3}

\paragraph{Setup of Fig.~3 of the main paper.} The left part of Fig.~3 in the main paper uses 30 held-out clips each from ARCTIC, H2O and EgoDemo (15 Std, 15 Pro). The ground-truth hands are rendered into the control video and perturbed in depth, in the image plane or in finger pose (finger rotations with the wrist fixed; magnitude measured as PA-MPJPE). Each clip uses 3 noise samples with $t$ drawn from the training range $[940, 1000]$; we report the relative increase of $\Lfm$ over the ground-truth control, in \% (mean $\pm$ s.e.m.\ over clips).
\noindent In the right part of Fig.~3 in the main paper, the number under each column is the ratio of $\Lfm$ under that control to $\Lfm$ under the ground-truth control, with the same noise and $t$; the error maps show the weighted error of the prediction $\hat{x}_0$ relative to the input, for illustration only.

\paragraph{More perturbations.} With the same setup as the left part of Fig.~3 in the main paper (same clips, noise samples and $t$), \cref{tab:supp_c1} adds larger magnitudes, hands moved farther, and temporal perturbations. All of them raise $\Lfm$ on all three datasets, and larger perturbations generally raise it more. For hands moved farther, the increase flattens on H2O and EgoDemo beyond $+20$\,cm, where much of the hand falls beyond $p_{85}$ and its depth saturates in the control video. \Cref{fig:supp_perturb} shows the same behavior on one clip from each of five datasets, including the unseen Gen-HumanEgo (finger-pose perturbations reach 28--33\,mm on these clips and are labeled PA 33\,mm). The effect of these perturbations on one clip 
can also be seen in the demo video on our \href{https://zhexinliang.github.io/CriticHand_page/}{project page}.

\begin{table}[t]
\centering
\footnotesize
\setlength{\tabcolsep}{3pt}
\caption{\textbf{Critic response to perturbed hands} (\cref{sec:supp_fig3}): relative increase of $\mathcal{L}_\mathrm{FM}$ (\%) over the ground-truth control, 30 clips per dataset, 3 noise samples each, $t\in[940,1000]$, real hands erased.}
\label{tab:supp_c1}
\begin{tabular*}{\linewidth}{@{\extracolsep{\fill}}lccc@{}}
\toprule
Perturbation & ARCTIC & H2O & EgoDemo \\
\midrule
\multicolumn{4}{l}{\textit{Spatial (Fig.~3 of the main paper, left)}} \\
Depth $-10$\,cm & +27.9\% & +87.9\% & +58.5\% \\
Depth $-20$\,cm & +78.2\% & +223.7\% & +126.8\% \\
Shift 20\,px & +40.6\% & +104.0\% & +62.2\% \\
Shift 40\,px & +68.5\% & +143.5\% & +79.4\% \\
Finger pose 20\,mm & +25.3\% & +42.2\% & +18.9\% \\
\midrule
\multicolumn{4}{l}{\textit{Farther}} \\
+5\,cm & +6.7\% & +29.9\% & +12.6\% \\
+10\,cm & +15.5\% & +53.0\% & +23.2\% \\
+20\,cm & +25.7\% & +65.1\% & +37.0\% \\
+30\,cm & +30.2\% & +63.2\% & +47.2\% \\
+40\,cm & +32.9\% & +51.1\% & +51.0\% \\
\midrule
\multicolumn{4}{l}{\textit{Temporal}} \\
Delay 2 frames & +47.8\% & +23.1\% & +10.1\% \\
Delay 5 frames & +87.0\% & +67.3\% & +34.4\% \\
Delay 10 frames & +100.8\% & +119.5\% & +61.2\% \\
Jitter $\sigma{=}5$\,mm & +17.4\% & +96.9\% & +46.1\% \\
Jitter $\sigma{=}10$\,mm & +36.0\% & +152.4\% & +80.8\% \\
\bottomrule
\end{tabular*}
\end{table}

\paragraph{Temporal perturbations.} To complement the spatial perturbations of the main paper, we also perturb the hands in time. We delay the ground-truth hand sequence by $k$ frames, or add independent 3D jitter to every hand in every frame (standard deviation $\sigma$ per axis), again with the same clips, noise samples and $t$. A 10-frame delay raises $\Lfm$ about as much as a spatial shift of similar 2D size (EgoDemo: $+61\%$ vs.\ $+62\%$ for a 20\,px shift). Jitter raises it more than its per-frame displacement alone would suggest on H2O and EgoDemo ($\sigma = 5$\,mm displaces the hands by only 6 and 4\,px, yet raises $\Lfm$ by $+97\%$ and $+46\%$), but less on ARCTIC ($+17\%$), where the hands are close to the camera and move fast.

\subsection{Noise level}
\label{sec:supp_noise}

In early experiments, we chose the noise range with a probe on three EgoDemo videos (\cref{tab:supp_probe}). For $t \leq 800$, the range of the low-noise expert, the perturbations barely change $\Lfm$; from $t = 940$ on the increase is clear and grows with $t$. The same holds on the ARCTIC and H2O clips of \cref{sec:supp_fig3}: at $t = 600$, no perturbation changes $\Lfm$ by more than 4.4\%. We therefore sample $t$ only from $[940, 1000]$. \Cref{fig:supp_noise} shows one clip across noise levels and different perturbations.

\subsection{Critic loss during training}
\label{sec:supp_critic_val}

\begin{figure}[t]
\centering
\includegraphics[width=\linewidth]{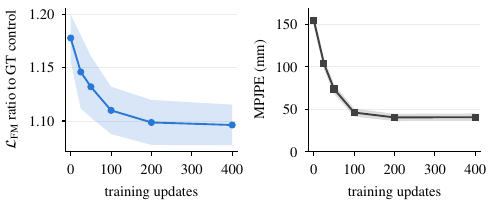}
\caption{\textbf{Critic loss during training} (label-free ACE-Ego-Hand, 35 training clips, $t = 960$). $\Lfm$ of the current prediction relative to the ground-truth control (left) and camera-space MPJPE (right); mean $\pm$ s.e.m.\ over clips.}
\label{fig:supp_critic_val}
\end{figure}

On 35 training clips (30 chosen at random and the 5 clips of our single-clip probes), we evaluate $\Lfm$ of each checkpoint of the label-free ACE-Ego-Hand~\cite{liu2026ace} run, relative to $\Lfm$ with the ground-truth control (\cref{fig:supp_critic_val}). While camera-space MPJPE falls from 155 to 41\,mm, the ratio falls from 1.18 to 1.10, and after 400 updates the ground-truth control still has a lower loss than the current prediction on 89\% of the clips: throughout training, the critic points the right way.

\begin{table}[t]
\centering
\caption{\textbf{Probe of the noise level} on three EgoDemo videos (control format slightly different from the final one): relative increase of $\mathcal{L}_{\mathrm{FM}}$ (\%) over the ground-truth control.}
\label{tab:supp_probe}
\footnotesize
\setlength{\tabcolsep}{3pt}
\resizebox{\linewidth}{!}{%
\begin{tabular}{l l cccc}
\toprule
$t$ & Expert & $x{+}10$\,cm & $z{+}8$\,cm & $z{+}20$\,cm & No mesh \\
\midrule
500--700 & low & ${\approx}0\%$ & 0--1\% & 0--1\% & slightly $<0$ \\
800 & low & +4.0\% & +2.1\% & +2.8\% & $-1.4\%$ \\
900 & high & +13.8\% & +1.1\% & +3.3\% & +0.1\% \\
940 & high & +30.4\% & +3.7\% & +7.0\% & +3.8\% \\
960 & high & +52.6\% & +7.3\% & +12.5\% & +14.2\% \\
980 & high & +75.8\% & +11.9\% & +22.1\% & +24.6\% \\
\bottomrule
\end{tabular}}
\end{table}

\begin{table}[t]
\centering
\caption{\textbf{Frozen vs.\ jointly trained critic} (label-free, means over the three target domains). Trainable: a LoRA on the critic is trained jointly with the hand model; everything else is as in the full method. w/o $\Ldepth$: ablation (e), tested on ACE-Ego-Hand only. Errors in mm.}
\label{tab:supp_frozen}
\scriptsize
\setlength{\tabcolsep}{2pt}
\begin{tabularx}{\linewidth}{@{}ll*{4}{>{\centering\arraybackslash}X}@{}}
\toprule
Model & Critic & MPJPE$^{*}$ & Root & W.-a.$^{*}$ & PA$^{*}$ \\
\midrule
\rowcolor{oursbg} ACE-Ego-Hand & frozen & 50.08 & 39.73 & 20.12 & 8.84 \\
 & trainable & 50.33 & 40.25 & 20.11 & 8.93 \\
 & frozen, w/o $\Ldepth$ & 66.98 & 55.27 & 21.39 & 8.89 \\
 & trainable, w/o $\Ldepth$ & 108.16 & 91.72 & 21.12 & 9.04 \\
\midrule
\rowcolor{oursbg} ViDiHand & frozen & 62.15 & 44.58 & 30.00 & 10.42 \\
 & trainable & 66.34 & 44.21 & 46.75 & 13.16 \\
\bottomrule
\end{tabularx}
\end{table}

\subsection{Frozen critic}
\label{sec:supp_frozen}

We train a LoRA~\cite{hu2021lora} on the critic jointly with the hand model, with everything else as in the full method (\cref{tab:supp_frozen}). On ViDiHand, the jointly trained critic leaves the depth unchanged but degrades the pose: the wrist-aligned error rises from 30.00 to 46.75\,mm, and PA-MPJPE$^*$ rises in all three target domains (from 10.42 to 13.16\,mm on average). On ACE-Ego-Hand, both critics reach the same accuracy (50.33 vs.\ 50.08\,mm); without $\Ldepth$, however, the jointly trained critic raises the camera-space error from 66.98 to 108.16\,mm, almost entirely in depth (root depth 55.27 to 91.72\,mm). Adding $\Ldepth$ prevents this increase in depth error.

\begin{figure*}[t]
\centering
\includegraphics[width=\textwidth]{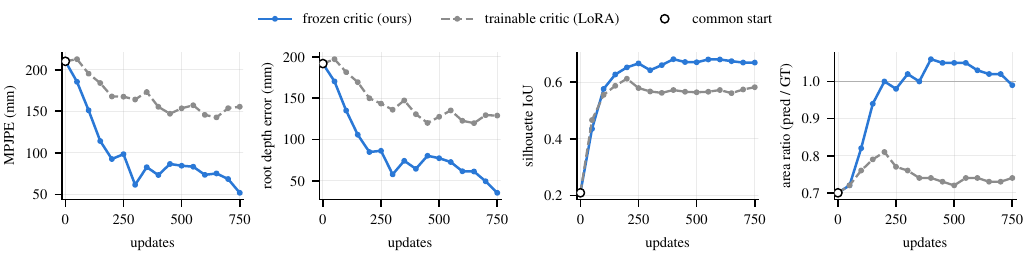}
\caption{\textbf{Frozen vs.\ trainable critic} (5B critic, 30 ARCTIC clips, same perturbed start). Left to right: 3D MPJPE, root-depth error, silhouette IoU and area ratio against the rendered ground truth. The trainable run was stopped at 750 updates.}
\label{fig:supp_freeze}
\end{figure*}

\noindent In a preliminary study with the smaller Wan2.2~\cite{wan2025wan} 5B critic (30 ARCTIC clips, hand region masked as in our method, no depth prior), we made the same comparison, with both critics starting from the same perturbed predictions (camera translation scaled by 1.25 and shifted by 5\,cm). With the frozen critic the hands move toward the ground truth; with the trainable critic they stay too far and too small (\cref{fig:supp_freeze}): after 750 updates, 3D MPJPE is 52.0 vs.\ 155.5\,mm and the silhouette area relative to the ground truth 0.99 vs.\ 0.74. We therefore keep the critic frozen.

\subsection{Why does the critic need hand masking?}
\label{sec:supp_keepreal}

To verify that the critic needs the real hands to be masked, we test a variant in which they stay visible in the critic's visual conditioning; everything else is as in the full method. The critic then reconstructs the visible real hands directly from the input and barely reacts to where the rendered hands are (\cref{tab:supp_keepreal_sens}): on EgoDemo, moving the hands 20\,cm closer raises $\Lfm$ by 4.5\% instead of 126.8\%, and shifts and pose changes have almost no effect. $\Lfm$ then carries no signal about the depth or position of the hands, which is why CriticHand masks the real hands in the critic's input.

\begin{table*}[t]
\centering
\scriptsize
\setlength{\tabcolsep}{3pt}
\caption{\textbf{Why does the critic need hand masking?} Relative increase of $\mathcal{L}_\mathrm{FM}$ (\%) over the ground-truth control (mean $\pm$ s.e.m., setup of Fig.~3 of the main paper) with the real hands erased from the critic's conditioning, as in CriticHand, or kept.}
\label{tab:supp_keepreal_sens}
\begin{tabular*}{\textwidth}{@{\extracolsep{\fill}}lcccccc@{}}
\toprule
 & \multicolumn{2}{c}{ARCTIC} & \multicolumn{2}{c}{H2O} & \multicolumn{2}{c}{EgoDemo} \\
\cmidrule(lr){2-3}\cmidrule(lr){4-5}\cmidrule(lr){6-7}
Perturbation & erased & kept & erased & kept & erased & kept \\
\midrule
depth $-20$\,cm & +78.2\,$\pm$\,6.9\% & +6.4\,$\pm$\,0.6\% & +223.7\,$\pm$\,10.4\% & +4.4\,$\pm$\,0.7\% & +126.8\,$\pm$\,8.9\% & +4.5\,$\pm$\,1.0\% \\
depth $-10$\,cm & +27.9\,$\pm$\,3.0\% & +4.2\,$\pm$\,0.4\% & +87.9\,$\pm$\,4.0\% & +4.2\,$\pm$\,0.4\% & +58.5\,$\pm$\,10.2\% & +4.8\,$\pm$\,0.4\% \\
shift 20\,px & +40.6\,$\pm$\,4.2\% & +1.1\,$\pm$\,0.2\% & +104.0\,$\pm$\,5.1\% & +1.3\,$\pm$\,0.2\% & +62.2\,$\pm$\,6.1\% & +1.5\,$\pm$\,0.4\% \\
shift 40\,px & +68.5\,$\pm$\,6.3\% & +0.2\,$\pm$\,0.4\% & +143.5\,$\pm$\,7.7\% & +0.4\,$\pm$\,0.3\% & +79.4\,$\pm$\,7.4\% & +0.0\,$\pm$\,0.5\% \\
pose 20\,mm & +25.3\,$\pm$\,2.8\% & +1.8\,$\pm$\,0.3\% & +42.2\,$\pm$\,3.1\% & +0.7\,$\pm$\,0.2\% & +18.9\,$\pm$\,2.2\% & +1.5\,$\pm$\,0.3\% \\
\bottomrule
\end{tabular*}
\end{table*}

\section{Additional results}
\label{sec:supp_results}

\subsection{Per-domain results}
\label{sec:supp_perdomain}

Tabs.~1--3 of the main paper report means over datasets. The per-dataset results, with all seven metrics, are given for label-free adaptation (Tab.~1) in \cref{tab:supp_tab1_domains}, for the ablation (Tab.~3) in \cref{tab:supp_tab3_domains}, and for joint training (Tab.~2) in \cref{tab:supp_tab2_labeled,tab:supp_tab2_target}. The main paper averages before rounding, so its numbers can differ by one in the last digit from the mean of the values shown.

\begin{table*}[t]
\centering
\caption{\textbf{Label-free adaptation per target domain} (Tab.~1 of the main paper reports their mean). $^{\dagger}$Unseen during adaptation;  Retrained: their own objective on our 1 h unlabeled video.}
\label{tab:supp_tab1_domains}
\footnotesize
\setlength{\tabcolsep}{3pt}
\resizebox{\textwidth}{!}{%
\begin{tabular}{ll ccccccc}
\toprule
Model & Adaptation & F1 & 2D error$^{*}$ & MPJPE$^{*}$ & Root depth & Wrist-aligned MPJPE$^{*}$ & PA-MPJPE$^{*}$ & Jitter \\
\midrule
\multicolumn{9}{l}{\textit{EgoDemo-Std}} \\
 & Released & 0.993 & 21.23 & 224.75 & 194.91 & 52.08 & 14.27 & 37.49 \\
\multirow{-2}{*}{S2HAND~\cite{chen2021model}} & Retrained & 0.993 & 10.06 & 56.94 & 45.72 & 25.25 & 12.31 & 19.50 \\
 & Released & 0.990 & 11.94 & 73.55 & 56.94 & 30.45 & 11.47 & 9.80 \\
\multirow{-2}{*}{V-HPOT~\cite{mucha2026towards}} & Retrained & 0.996 & 10.75 & 48.60 & 36.68 & 27.17 & 11.22 & 8.09 \\
 & Released & 0.923 & 28.49 & 198.96 & 175.32 & 38.46 & 15.72 & 8.73 \\
\multirow{-2}{*}{ViDiHand~\cite{wang2026surprising}} & \cellcolor{oursbg}CriticHand (ours) & \cellcolor{oursbg}\textbf{0.983} & \cellcolor{oursbg}\textbf{15.33} & \cellcolor{oursbg}\textbf{51.70} & \cellcolor{oursbg}\textbf{37.19} & \cellcolor{oursbg}\textbf{30.33} & \cellcolor{oursbg}\textbf{11.35} & \cellcolor{oursbg}\textbf{7.79} \\
 & Released & 1.000 & 8.19 & 45.69 & \textbf{31.95} & 23.92 & \textbf{8.51} & 7.56 \\
\multirow{-2}{*}{MINT~\cite{zhu2026mint}} & \cellcolor{oursbg}CriticHand (ours) & \cellcolor{oursbg}1.000 & \cellcolor{oursbg}\textbf{7.87} & \cellcolor{oursbg}\textbf{32.81} & \cellcolor{oursbg}32.78 & \cellcolor{oursbg}\textbf{23.52} & \cellcolor{oursbg}8.53 & \cellcolor{oursbg}\textbf{7.25} \\
 & Released & 0.999 & 9.14 & 154.35 & 140.72 & \textbf{18.44} & 9.06 & 1.95 \\
\multirow{-2}{*}{ACE-Ego-Hand} & \cellcolor{oursbg}CriticHand (ours) & \cellcolor{oursbg}0.999 & \cellcolor{oursbg}\textbf{7.86} & \cellcolor{oursbg}\textbf{37.12} & \cellcolor{oursbg}\textbf{31.35} & \cellcolor{oursbg}18.70 & \cellcolor{oursbg}\textbf{9.02} & \cellcolor{oursbg}\textbf{1.34} \\
\midrule
\multicolumn{9}{l}{\textit{EgoDemo-Pro}} \\
 & Released & 0.977 & 23.05 & 249.23 & 225.69 & 64.31 & 14.43 & 45.02 \\
\multirow{-2}{*}{S2HAND} & Retrained & 0.977 & 12.90 & 93.10 & 83.24 & 29.66 & 13.35 & 24.20 \\
 & Released & 0.973 & 16.03 & 135.88 & 109.65 & 36.69 & 12.80 & 14.48 \\
\multirow{-2}{*}{V-HPOT} & Retrained & 0.987 & 13.39 & 63.12 & 49.40 & 28.18 & 12.27 & 10.67 \\
 & Released & 0.875 & 33.43 & 232.19 & 212.40 & 46.30 & 18.06 & 9.54 \\
\multirow{-2}{*}{ViDiHand} & \cellcolor{oursbg}CriticHand (ours) & \cellcolor{oursbg}\textbf{0.992} & \cellcolor{oursbg}\textbf{15.00} & \cellcolor{oursbg}\textbf{48.99} & \cellcolor{oursbg}\textbf{33.31} & \cellcolor{oursbg}\textbf{32.53} & \cellcolor{oursbg}\textbf{10.96} & \cellcolor{oursbg}\textbf{8.43} \\
 & Released & 0.999 & \textbf{7.52} & 72.39 & 57.19 & 23.55 & 7.67 & 8.16 \\
\multirow{-2}{*}{MINT} & \cellcolor{oursbg}CriticHand (ours) & \cellcolor{oursbg}\textbf{1.000} & \cellcolor{oursbg}7.59 & \cellcolor{oursbg}\textbf{36.25} & \cellcolor{oursbg}\textbf{26.39} & \cellcolor{oursbg}\textbf{23.33} & \cellcolor{oursbg}\textbf{7.63} & \cellcolor{oursbg}\textbf{7.73} \\
 & Released & 0.999 & 9.47 & 150.87 & 127.32 & 23.13 & 9.13 & 2.13 \\
\multirow{-2}{*}{ACE-Ego-Hand} & \cellcolor{oursbg}CriticHand (ours) & \cellcolor{oursbg}0.999 & \cellcolor{oursbg}\textbf{9.24} & \cellcolor{oursbg}\textbf{37.44} & \cellcolor{oursbg}\textbf{25.29} & \cellcolor{oursbg}\textbf{21.25} & \cellcolor{oursbg}\textbf{8.98} & \cellcolor{oursbg}\textbf{1.55} \\
\midrule
\multicolumn{9}{l}{\textit{Gen-HumanEgo$^{\dagger}$}} \\
 & Released & 0.960 & 28.67 & 282.54 & 204.60 & 77.05 & 16.87 & 49.22 \\
\multirow{-2}{*}{S2HAND} & Retrained & 0.963 & 19.50 & 102.43 & 61.44 & 42.75 & 13.20 & 34.69 \\
 & Released & 0.936 & 23.90 & 89.67 & 39.36 & 39.30 & 15.65 & 13.24 \\
\multirow{-2}{*}{V-HPOT} & Retrained & 0.941 & 22.41 & 95.00 & 46.71 & 38.29 & 14.32 & 10.60 \\
 & Released & 0.956 & 23.74 & 274.00 & 224.56 & 36.59 & 11.94 & 9.00 \\
\multirow{-2}{*}{ViDiHand} & \cellcolor{oursbg}CriticHand (ours) & \cellcolor{oursbg}\textbf{0.990} & \cellcolor{oursbg}\textbf{13.34} & \cellcolor{oursbg}\textbf{85.75} & \cellcolor{oursbg}\textbf{63.24} & \cellcolor{oursbg}\textbf{27.15} & \cellcolor{oursbg}\textbf{8.96} & \cellcolor{oursbg}\textbf{7.85} \\
 & Released & 0.995 & 11.78 & 52.22 & \textbf{30.10} & 22.31 & \textbf{7.53} & 8.79 \\
\multirow{-2}{*}{MINT} & \cellcolor{oursbg}CriticHand (ours) & \cellcolor{oursbg}0.995 & \cellcolor{oursbg}\textbf{10.62} & \cellcolor{oursbg}\textbf{45.52} & \cellcolor{oursbg}37.63 & \cellcolor{oursbg}\textbf{21.84} & \cellcolor{oursbg}7.58 & \cellcolor{oursbg}\textbf{8.17} \\
 & Released & 0.996 & 12.98 & 219.95 & 186.83 & 21.87 & 8.52 & 3.28 \\
\multirow{-2}{*}{ACE-Ego-Hand} & \cellcolor{oursbg}CriticHand (ours) & \cellcolor{oursbg}\textbf{0.997} & \cellcolor{oursbg}\textbf{10.31} & \cellcolor{oursbg}\textbf{75.67} & \cellcolor{oursbg}\textbf{62.56} & \cellcolor{oursbg}\textbf{20.41} & \cellcolor{oursbg}\textbf{8.51} & \cellcolor{oursbg}\textbf{2.48} \\
\bottomrule
\end{tabular}}
\end{table*}
\begin{table*}[t]
\centering
\caption{\textbf{Ablation per target domain} on ACE-Ego-Hand (Tab.~3 of the main paper reports their mean; $^{\dagger}$unseen during adaptation). The composition of each variant is given in \cref{tab:supp_ablcomp}.}
\label{tab:supp_tab3_domains}
\footnotesize
\setlength{\tabcolsep}{3pt}
\resizebox{\textwidth}{!}{%
\begin{tabular}{l ccc ccccccc}
\toprule
Variant & Critic loss & $\mathcal{L}_{\mathrm{depth}}$ & $\mathcal{L}_{\mathrm{att}}$, $\mathcal{L}_{\mathrm{pres}}$ & F1 & 2D error$^{*}$ & MPJPE$^{*}$ & Root depth & Wrist-aligned MPJPE$^{*}$ & PA-MPJPE$^{*}$ & Jitter \\
\midrule
\multicolumn{11}{l}{\textit{EgoDemo-Std}} \\
Released & \multicolumn{3}{c}{\emph{no training}} & 0.999 & 9.14 & 154.35 & 140.72 & 18.44 & 9.06 & 1.95 \\
DA3~\cite{lin2025depth} alignment & \multicolumn{3}{c}{\emph{no training}} & 0.999 & 19.82 & 75.43 & 62.29 & 18.44 & 9.06 & 7.05 \\
(a) & -- & \checkmark & \checkmark & 0.999 & 21.95 & 53.31 & 30.93 & 29.29 & 13.30 & \textbf{1.32} \\
(b) & self-training & \checkmark & \checkmark & 0.999 & 15.33 & 45.03 & 32.36 & \textbf{18.20} & 9.13 & 1.46 \\
(c) & 2D masks & \checkmark & \checkmark & 0.999 & 8.96 & \textbf{33.66} & \textbf{25.84} & 23.21 & 10.11 & 1.43 \\
(d) & $\mathcal{L}_{\mathrm{FM}}$ & -- & -- & 0.996 & 8.39 & 40.40 & 32.70 & 20.44 & 9.28 & 1.57 \\
(e) & $\mathcal{L}_{\mathrm{FM}}$ & -- & \checkmark & 0.999 & \textbf{7.43} & 44.30 & 38.13 & 19.82 & \textbf{9.00} & 1.60 \\
(f) & $\mathcal{L}_{\mathrm{FM}}$ & \checkmark & -- & 0.991 & 10.42 & 42.24 & 31.83 & 20.35 & 9.65 & \textbf{1.32} \\
\rowcolor{oursbg}Full (CriticHand) & $\mathcal{L}_{\mathrm{FM}}$ & \checkmark & \checkmark & 0.999 & 7.86 & 37.12 & 31.35 & 18.70 & 9.02 & 1.34 \\
\midrule
\multicolumn{11}{l}{\textit{EgoDemo-Pro}} \\
Released & \multicolumn{3}{c}{\emph{no training}} & 0.999 & 9.47 & 150.87 & 127.32 & 23.13 & 9.13 & 2.13 \\
DA3~\cite{lin2025depth} alignment & \multicolumn{3}{c}{\emph{no training}} & 0.999 & 12.58 & 70.50 & 53.34 & 23.14 & 9.14 & 7.29 \\
(a) & -- & \checkmark & \checkmark & 0.999 & 21.02 & 49.46 & 25.99 & 30.59 & 12.42 & 1.59 \\
(b) & self-training & \checkmark & \checkmark & 0.999 & 10.97 & 48.82 & 31.31 & 23.05 & 9.18 & 1.68 \\
(c) & 2D masks & \checkmark & \checkmark & 0.998 & 10.83 & 47.05 & 27.11 & 34.40 & 9.43 & 1.66 \\
(d) & $\mathcal{L}_{\mathrm{FM}}$ & -- & -- & 0.995 & 9.83 & 42.90 & 30.85 & 23.82 & 9.50 & 1.71 \\
(e) & $\mathcal{L}_{\mathrm{FM}}$ & -- & \checkmark & 0.999 & \textbf{8.90} & 45.29 & 33.64 & 23.03 & 9.17 & 1.73 \\
(f) & $\mathcal{L}_{\mathrm{FM}}$ & \checkmark & -- & 0.985 & 11.39 & 43.55 & 26.44 & 23.62 & 9.94 & \textbf{1.54} \\
\rowcolor{oursbg}Full (CriticHand) & $\mathcal{L}_{\mathrm{FM}}$ & \checkmark & \checkmark & 0.999 & 9.24 & \textbf{37.44} & \textbf{25.29} & \textbf{21.25} & \textbf{8.98} & 1.55 \\
\midrule
\multicolumn{11}{l}{\textit{Gen-HumanEgo$^{\dagger}$}} \\
Released & \multicolumn{3}{c}{\emph{no training}} & 0.996 & 12.98 & 219.95 & 186.83 & 21.87 & 8.52 & 3.28 \\
DA3~\cite{lin2025depth} alignment & \multicolumn{3}{c}{\emph{no training}} & 0.996 & 22.45 & 110.83 & 81.95 & 21.86 & 8.51 & 10.06 \\
(a) & -- & \checkmark & \checkmark & 0.997 & 18.56 & 79.44 & 64.77 & 30.84 & 13.01 & \textbf{2.40} \\
(b) & self-training & \checkmark & \checkmark & 0.997 & 15.11 & 82.92 & 69.04 & 21.53 & 8.55 & 2.62 \\
(c) & 2D masks & \checkmark & \checkmark & 0.996 & 11.40 & 91.02 & 70.09 & 29.53 & 9.85 & 2.62 \\
(d) & $\mathcal{L}_{\mathrm{FM}}$ & -- & -- & 0.996 & 10.88 & 105.03 & 87.77 & 21.61 & 8.72 & 2.77 \\
(e) & $\mathcal{L}_{\mathrm{FM}}$ & -- & \checkmark & 0.996 & 10.63 & 111.36 & 94.04 & 21.31 & \textbf{8.50} & 2.79 \\
(f) & $\mathcal{L}_{\mathrm{FM}}$ & \checkmark & -- & 0.994 & 10.85 & 76.99 & 63.48 & 21.06 & 8.85 & 2.45 \\
\rowcolor{oursbg}Full (CriticHand) & $\mathcal{L}_{\mathrm{FM}}$ & \checkmark & \checkmark & 0.997 & \textbf{10.31} & \textbf{75.67} & \textbf{62.56} & \textbf{20.41} & 8.51 & 2.48 \\
\bottomrule
\end{tabular}}
\end{table*}

\subsection{Joint training: full results}
\label{sec:supp_joint}

\Cref{tab:supp_tab2_labeled,tab:supp_tab2_target} give Tab.~2 of the main paper with all seven metrics, for the four labeled datasets and the three target domains separately, including $\lgt = 0.3$ and 0.1.

\paragraph{Relative weight of the two objectives.} We compare the gradient norms of the supervised and label-free objectives over the trainable parameters, before clipping (ACE-Ego-Hand; the label-free side includes all label-free terms, not only $\Lfm$). The median ratio is $9.6\times$ at $\lgt = 1$, so the supervised term dominates the update, and $4.1\times$ and $1.8\times$ at $\lgt = 0.3$ and 0.1.

\subsection{Released models}
\label{sec:supp_released}

Before choosing which models to adapt, we evaluated the released weights of 16 recent hand reconstruction models with their official inference code (\cref{tab:supp_released}). ACE-Ego-Hand and MINT have the lowest wrist-aligned error on the target domains and the lowest PA errors (MINT on the target domains, ACE-Ego-Hand on the labeled datasets), yet ACE-Ego-Hand places hands far from their true depth on the target domains (177.7\,mm camera-space error, vs.\ 60.4\,mm for MINT), which is the error CriticHand addresses. WiLoR and AnyHand come close to MINT in camera space but have about 50\% larger wrist-aligned error. ViDiHand misses many hands (F1 0.910 on the target domains). We therefore adapt ACE-Ego-Hand and MINT, the two most accurate models in hand pose, and ViDiHand, which lets us test the recovery of missed hands.

\begin{table*}[t]
\centering
\caption{\textbf{Released models} on a subset of the seven test sets (one window of at most 81 frames from each test clip), evaluated with the MANO~\cite{romero2022embodied} joint readout of our main tables. Means over the three target domains and over the four labeled datasets. $^{\ddagger}$Left hand mirrored as in HandFlow's original pipeline. $^{\S}$HaWoR's DROID-SLAM~\cite{teed2021droid} fails on short windows with little camera motion; there (177 of 684 windows) we use a static camera, which only affects its infilling of undetected frames.}
\label{tab:supp_released}
\footnotesize
\setlength{\tabcolsep}{3pt}
\resizebox{\textwidth}{!}{%
\begin{tabular}{l ccccc ccccc}
\toprule
& \multicolumn{5}{c}{Target domains} & \multicolumn{5}{c}{Labeled datasets} \\
\cmidrule(lr){2-6}\cmidrule(lr){7-11}
Model & F1 & MPJPE$^{*}$ & Root depth & Wrist-aligned MPJPE$^{*}$ & PA-MPJPE$^{*}$ & F1 & MPJPE$^{*}$ & Root depth & Wrist-aligned MPJPE$^{*}$ & PA-MPJPE$^{*}$ \\
\midrule
\rowcolor{oursbg} ACE-Ego-Hand & 0.994 & 177.70 & 154.64 & \textbf{22.03} & 9.11 & \textbf{0.988} & \textbf{35.40} & \textbf{20.62} & \textbf{14.04} & \textbf{7.02} \\
\rowcolor{oursbg} MINT & \textbf{0.995} & \textbf{60.44} & 40.11 & 24.23 & \textbf{8.29} & 0.978 & 70.26 & 41.94 & 27.11 & 10.28 \\
ViDiHand & 0.910 & 235.66 & 209.41 & 43.40 & 15.85 & 0.857 & 119.06 & 59.66 & 41.03 & 17.99 \\
WiLoR~\cite{potamias2025wilor} & 0.960 & 62.26 & 43.13 & 38.26 & 9.97 & 0.962 & 55.22 & 26.84 & 24.86 & 9.59 \\
AnyHand~\cite{si2026anyhand} & 0.960 & 61.49 & \textbf{38.61} & 35.75 & 10.03 & 0.962 & 63.58 & 35.82 & 23.91 & 9.56 \\
HandDGP~\cite{valassakis2024handdgp} & 0.964 & 70.91 & 41.47 & 44.53 & 13.26 & 0.962 & 100.02 & 57.85 & 47.49 & 13.96 \\
HandFlow~\cite{xu2026handflow}$^{\ddagger}$ & 0.967 & 130.26 & 101.59 & 27.79 & 10.84 & 0.966 & 89.69 & 77.45 & 30.90 & 10.83 \\
HaMeR~\cite{pavlakos2024reconstructing} & 0.960 & 67.33 & 59.28 & 43.45 & 9.49 & 0.912 & 80.83 & 39.60 & 40.10 & 12.89 \\
OmniHands~\cite{lin2024omnihands} & 0.948 & 85.72 & 59.27 & 42.83 & 11.90 & 0.876 & 104.17 & 59.85 & 41.30 & 13.12 \\
InterWild~\cite{moon2023bringing} & 0.935 & 79.91 & 48.11 & 51.91 & 12.25 & 0.853 & 102.04 & 52.31 & 45.21 & 14.90 \\
WildHands~\cite{prakash20243d} & 0.729 & 159.54 & 71.44 & 58.29 & 20.68 & 0.890 & 105.37 & 55.48 & 41.54 & 15.77 \\
Hamba~\cite{chharia2024hamba} & 0.830 & 107.93 & 51.14 & 59.76 & 17.52 & 0.815 & 104.26 & 34.04 & 47.80 & 17.29 \\
PAD-Hand~\cite{ismayilzada2026pad} & 0.961 & 75.57 & 54.11 & 41.73 & 10.80 & 0.959 & 72.32 & 32.71 & 30.02 & 11.93 \\
HaWoR~\cite{zhang2025hawor}$^{\S}$ & 0.830 & 125.40 & 66.66 & 46.01 & 16.35 & 0.919 & 88.35 & 42.99 & 33.68 & 12.14 \\
Dyn-HaMR~\cite{yu2025dyn} & 0.959 & 85.77 & 71.30 & 24.49 & 10.03 & 0.892 & 97.46 & 47.49 & 34.34 & 15.53 \\
EgoForce~\cite{millerdurai2026egoforce} & 0.897 & 108.23 & 58.92 & 52.65 & 15.20 & 0.945 & 80.31 & 38.18 & 32.25 & 12.07 \\
\bottomrule
\end{tabular}}
\end{table*}

\subsection{Why do released models misplace hands?}
\label{sec:supp_why}

The target domains differ from the training data in both the capture device and the data distribution (scenes, activities, hand appearance), and our setup does not separate the two. Even with the correct intrinsics as input, the released models place hands at the wrong depth, and the direction of the error depends on the data: hands are placed too far on EgoDemo and Gen-HumanEgo but too close on Ego4D~\cite{grauman2022ego4d}. Labels from other capture setups transfer poorly: fine-tuning ACE-Ego-Hand on 3.5\,h of labeled clips from four datasets reduces its target-domain camera-space error only from 175 to 158\,mm, whereas our objective on one hour of unlabeled target video reduces it to 50\,mm. This motivates supervision that does not depend on labels from a particular capture setup and instead works on the unlabeled video of the new domain.

\subsection{More qualitative results}
\label{sec:supp_qual}

\paragraph{Label-free adaptation.} \Cref{fig:supp_qual} follows the layout of Fig.~4 of the main paper, with two further test clips per target domain: for each clip, the camera view (top) and side view (bottom) of the released model and ours for each hand model, and the ground truth. In the side view, the ground truth is overlaid in green and the wrist trajectory over the clip is drawn as a line.

\paragraph{Ego4D.} The demo video on our \href{https://zhexinliang.github.io/CriticHand_page/}{project page} shows the Ego4D clip of Fig.~6 of the main paper over time, in the camera view and the side view.

\subsection{Amount of unlabeled video}
\label{sec:supp_scale}

The main paper adapts on one hour of EgoDemo video. For ACE-Ego-Hand in the joint setting, we also trained on the whole EgoDemo training pool (26.1\,h; \cref{tab:supp_scale}). With 12 unlabeled clips per update, 400 updates see 4,800 clips: about 3.6 passes over the 1\,h pool, or mostly distinct clips from the full pool. At 400 updates the two pools give nearly the same result (target domains 91.84 vs.\ 92.76\,mm): with the same number of updates, more diverse unlabeled video does not help. Training longer on the full pool keeps lowering the target-domain error (from 92.76 to 58.78\,mm after 3,200 updates), while the labeled datasets stay at about 21\,mm.

\begin{table*}[t]
\centering
\caption{\textbf{Amount of unlabeled video} (ACE-Ego-Hand, joint setting). One hour (main paper) or the whole EgoDemo training pool (26.1\,h) of unlabeled video, trained jointly with the labeled pool. Means over the three target domains and over the four labeled datasets; errors in mm, 2D error in px, jitter in mm/frame$^2$. $^\dagger$Main paper (Tab.~2).}
\label{tab:supp_scale}
\scriptsize
\setlength{\tabcolsep}{3pt}
\begin{tabular*}{\textwidth}{@{\extracolsep{\fill}}llr ccccccc ccccccc@{}}
\toprule
& & & \multicolumn{7}{c}{Target domains} & \multicolumn{7}{c}{Labeled datasets} \\
\cmidrule(lr){4-10}\cmidrule(l){11-17}
Setting & Video & Updates & F1 & 2D$^{*}$ & MPJPE$^{*}$ & Root & W.-a.$^{*}$ & PA$^{*}$ & Jitter & F1 & 2D$^{*}$ & MPJPE$^{*}$ & Root & W.-a.$^{*}$ & PA$^{*}$ & Jitter \\
\midrule
Released & -- & 0 & 0.998 & 10.53 & 175.06 & 151.62 & 21.15 & 8.90 & 2.45 & 0.993 & 8.07 & 31.51 & 20.14 & 12.73 & 6.44 & 2.03 \\
\midrule
Joint & 1\,h$^\dagger$ & 400 & 0.998 & 8.95 & 91.84 & 75.98 & 20.54 & 8.84 & 2.15 & 0.999 & 7.17 & 20.60 & 13.71 & 11.34 & 5.78 & 2.19 \\
Joint & 26.1\,h & 400 & 0.998 & 8.99 & 92.76 & 76.70 & 20.55 & 8.84 & 2.15 & 0.999 & 7.21 & 20.74 & 13.83 & 11.36 & 5.79 & 2.18 \\
Joint & 26.1\,h & 3200 & 0.999 & 8.77 & 58.78 & 45.71 & 20.96 & 8.71 & 1.95 & 0.999 & 6.81 & 20.96 & 14.10 & 10.94 & 5.59 & 2.04 \\
\bottomrule
\end{tabular*}
\end{table*}

\section{Baselines and ablations}
\label{sec:supp_baselines}

\subsection{Baselines that replace the critic}
\label{sec:supp_replace}

To make these baselines as strong as possible, all three use the same SAM masks and DA3 depth as CriticHand, and self-training and 2D masks keep our data, schedule, regularizers and hand gating, and only replace $\Lfm$.

\paragraph{DA3 alignment} (no training). This baseline tests whether a monocular depth prior alone is enough to fix the depth of the released hands. In every frame, each released hand is translated along the ray through its wrist so that the median depth of its rendered mesh matches the median DA3 depth inside its SAM~\cite{carion2026sam} region. Pose and shape are unchanged, so wrist-aligned and PA-MPJPE equal those of the released model. Frames are aligned independently, without temporal smoothing, which raises jitter from 2.45 to 8.13\,mm/frame$^2$. It roughly halves the camera-space error of the released model but stays far behind CriticHand (85.58 vs.\ 50.08\,mm, means over the target domains): per-frame depth from a monocular model is too noisy to place hands accurately, and it cannot correct their pose.

\paragraph{Self-training.} This baseline tests whether the released model's own predictions, filtered and corrected in depth, can replace the critic as a learning signal. $\Lfm$ is replaced by the supervised loss $\Lgt$ on pseudo-labels from the frozen released model. To make this baseline as strong as possible, we use only reliable pseudo-labels: a hand is kept only if the released model predicts it, its silhouette has IoU $\geq 0.5$ with SAM, at least 80\% of its rendered pixels fall on SAM, and it passes a DA3 consistency check; kept hands are shifted along the camera ray to match the DA3 depth. About 30\% of hands are kept. Weight 1. Because the pseudo-labels inherit the released model's pose, self-training leaves the wrist-aligned error essentially unchanged (20.93 vs.\ 21.15\,mm for the released model) and reaches a higher camera-space error than CriticHand (58.93 vs.\ 50.08\,mm).

\paragraph{2D masks.} This baseline tests whether matching the hand silhouette to SAM is enough, \ie, whether the critic only acts as a 2D alignment term. $\Lfm$ is replaced by $1 -$ soft IoU between the soft rendered silhouette of the drawn hands and the SAM mask, on frames whose SAM mask has at least 300\,px, which skips small, unreliable masks. Weight 1. A silhouette constrains the outline of the hand but not its articulation: many finger poses produce nearly the same mask. The mask loss can therefore be lowered by distorting the pose, and the wrist-aligned error rises above that of the released model (29.05 vs.\ 21.15\,mm), whereas the critic, which judges the rendered hands against the video content of the hand region, keeps it slightly below (20.12\,mm). CriticHand also has the lower camera-space error on average (50.08 vs.\ 57.25\,mm).

\subsection{Complete self-supervised methods}
\label{sec:supp_selfsup}

\paragraph{S2HAND.} Starting from its released FreiHAND~\cite{zimmermann2019freihand} weights, we fine-tune it on hand crops of our one hour of unlabeled video with its own self-supervised objective and learning-rate schedule for 10 epochs. As in the original method, 2D keypoints come from OpenPose~\cite{cao2019openpose}; crops come from the YOLO hand detector of WiLoR. ``Released'' in Tab.~1 is the FreiHAND model without fine-tuning.

\paragraph{V-HPOT.} We start from its released HOT3D~\cite{banerjee2025hot3d} weights with its own preprocessing. 
In Tab.~1 of the main paper, we adapt it with its own objective on our hour of unlabeled video for 25 updates of 32 frames (its default optimizer, SGD with learning rate 0.3) and then freeze it. \cref{tab:supp_vhpot} lists the other settings we tried, among them its per-batch test-time optimization: the weights are reset before each batch of 32 test frames, one adaptation step is taken, and the batch is predicted. The released code adapts only a few of the batches; since the weights are reset anyway, this leaves most frames unadapted, so we adapt every batch.

\begin{table}[t]
\centering
\caption{\textbf{V-HPOT settings}, means over the three target domains. Online: adapts on the first 960 test frames and then freezes (paper), or also on every 300th batch (released code); mean over four orders of the test stream. Continual: keeps adapting on the hour of unlabeled video. Tab.~1 of the main paper reports the 25-update setting.}
\label{tab:supp_vhpot}
\footnotesize
\setlength{\tabcolsep}{3pt}
\begin{tabular*}{\linewidth}{@{\extracolsep{\fill}}llcc@{}}
\toprule
Setting & Adapts on & MPJPE$^{*}\downarrow$ & F1$\uparrow$ \\
\midrule
Released, no adaptation & -- & 99.70 & 0.966 \\
Per-batch reset & test batch & 92.37 & 0.974 \\
Online, paper: first 960 frames & test stream & 103.24 & 0.870 \\
Online, code: + every 300th & test stream & 78.18 & 0.963 \\
25 updates, then frozen (Tab.~1) & 1\,h video & 68.91 & 0.974 \\
Continual, lr 0.3, 1 epoch & 1\,h video & 265.31 & 0.985 \\
Continual, lr 0.3, 3.6 ep. & 1\,h video & 318.84 & 0.981 \\
Continual, lr 0.03, 1 epoch & 1\,h video & 155.32 & 0.978 \\
Continual, lr 0.03, 3.6 ep. & 1\,h video & 213.06 & 0.992 \\
\bottomrule
\end{tabular*}
\end{table}

\begin{table}[t]
\centering
\caption{\textbf{Composition of the ablations} in Tab.~3 of the main paper. Missed hands: missed hands are drawn into the control video. In (f), missed hands are still drawn but nothing raises their existence probability.}
\label{tab:supp_ablcomp}
\footnotesize
\setlength{\tabcolsep}{3pt}
\begin{tabular}{l cccc}
\toprule
Variant  & $\mathcal{L}_{\mathrm{FM}}$  & $\mathcal{L}_{\mathrm{depth}}$  & Missed hands  & $\mathcal{L}_{\mathrm{att}}$, $\mathcal{L}_{\mathrm{pres}}$ \\
\midrule
(a) w/o critic  & --  & \checkmark  & \checkmark  & \checkmark \\
(b) self-training  & replaced  & \checkmark  & \checkmark  & \checkmark \\
(c) 2D masks  & replaced  & \checkmark  & \checkmark  & \checkmark \\
(d) critic only  & \checkmark  & --  & --  & -- \\
(e) w/o $\mathcal{L}_{\mathrm{depth}}$  & \checkmark  & --  & \checkmark  & \checkmark \\
(f) w/o $\mathcal{L}_{\mathrm{att}}$, $\mathcal{L}_{\mathrm{pres}}$  & \checkmark  & \checkmark  & \checkmark  & -- \\
\rowcolor{oursbg} Full  & \checkmark  & \checkmark  & \checkmark  & \checkmark \\
\bottomrule
\end{tabular}
\end{table}

The recommended online mode, which adapts on the first 960 test frames and then freezes the weights, is less stable on our test sets (93.5--117.7\,mm over four stream orders, two of them worse than the released model). Adapting longer on our hour of unlabeled video degrades it: its scale-consistency loss keeps decreasing by shrinking the predicted depth, so the hands drift toward the camera. 
The 25-update setting is the strongest we tried and is the one in Tab.~1 of the main paper; every V-HPOT setting remains behind CriticHand with each hand model (38.2–62.2 mm). 
V-HPOT predicts keypoints only and is drawn as a skeleton in Fig.~5.

\subsection{Composition of the ablations}
\label{sec:supp_ablcomp}

The missed-hand module has three parts: (1) a hand missed by the initial model but found by SAM is drawn into the control video, so the critic gives it gradients; (2) $\Latt$ pulls its silhouette toward the SAM region; (3) $\Lpres$ pushes its existence probability toward 1. \Cref{tab:supp_ablcomp} lists which parts each ablation keeps. In (f), missed hands are still drawn and the critic can still move them, but nothing raises their existence probability, so they remain below 0.5 and still count as missed (F1 0.990). At the other extreme, (d) keeps only the critic, with neither the depth anchor nor the missed-hand module; it already lowers the camera-space error of the released model from 175.06 to 62.78\,mm, showing that the critic itself is the main source of supervision.

\begin{table}[t]
\centering
\caption{\textbf{Regions, gating and missed hands} (ACE-Ego-Hand, label-free, means over the three target domains). Regions ($m$, $W$, hole in the scene depth, region of $\Ldepth$): from SAM, from the hands predicted by the initial model, or from those of the current model at every step. Gating: which hands are drawn, fixed by the initial model or given by the model being trained. Recovery: with or without the missed-hand module (\cref{sec:supp_losses}); without it, SAM is not used at all. FN: ground-truth hands without a true positive, summed over the three domains. Errors in mm.}
\label{tab:supp_sam}
\scriptsize
\setlength{\tabcolsep}{2pt}
\begin{tabularx}{\linewidth}{@{}llc*{5}{>{\centering\arraybackslash}X}@{}}
\toprule
Regions & Gating & Recovery & F1 & FN & MPJPE$^{*}$ & Root & W.-a.$^{*}$ \\
\midrule
\multicolumn{3}{@{}l}{Released} & 0.998 & 2,473 & 175.06 & 151.62 & 21.15 \\
\midrule
\rowcolor{oursbg} SAM & initial & \checkmark & 0.998 & 2,124 & 50.08 & 39.73 & 20.12 \\
initial & initial & \checkmark & 0.998 & 1,894 & 49.98 & 39.89 & 20.18 \\
current & initial & \checkmark & 0.999 & 1,772 & 49.93 & 39.56 & 20.16 \\
SAM & trained & \checkmark & 0.998 & 2,079 & 50.41 & 40.30 & 20.36 \\
\midrule
initial & initial & -- & 0.993 & 13,737 & 52.85 & 40.17 & 21.12 \\
current & initial & -- & 0.992 & 14,487 & 52.50 & 39.79 & 21.02 \\
\bottomrule
\end{tabularx}
\end{table}

\subsection{Regions, gating and missed hands}
\label{sec:supp_sam}

We vary the fixed regions and the fixed gating of Sec.~3.4 of the main paper, and the recovery of missed hands (\cref{tab:supp_sam}).

\paragraph{Regions.} The regions (the mask $m$, the weights $W$, the hole in the scene depth and the region of $\Ldepth$) can also be taken from the predicted hands; only hands that the initial model misses keep their SAM region. The predictions of the initial model, or of the current model at every step, give similar accuracy on ACE-Ego-Hand (49.98 and 49.93 vs.\ 50.08\,mm; two seeds of the full method differ by 0.27\,mm) and on ViDiHand (62.18 and 63.75 vs.\ 62.15\,mm). Without $\Ldepth$, however, regions that follow the current prediction raise the error of ablation (e) from 66.98 to 71.08\,mm (root depth 55.27 to 59.02\,mm), in all three target domains. In an early version where the hole in the scene depth followed the predicted silhouette, the hand model moved its meshes off the real hands so that their depth stayed visible to the critic: the fraction of real-hand pixels left in the control video rose from 5.3\% to 21.5\% after 150 updates. We therefore keep the regions fixed.

\paragraph{Gating.} We also let the model being trained, instead of the initial model, decide which hands are drawn: each hand is blended softly into the control video according to its current existence probability, which thus receives a gradient. The model could then lower $\Lfm$ by hiding hands, but we do not observe this: the number of missed hands (2,079 vs.\ 2,124) and the error (50.41 vs.\ 50.08\,mm) stay about the same. The method is thus not sensitive to this choice; we keep the gating fixed, which rules out hiding by construction.

\paragraph{Missed hands.} We also train without SAM: the regions come only from the predicted hands and the missed-hand module (\cref{sec:supp_ablcomp}) is off, so a hand that the initial model misses is not drawn and usually stays visible in the critic's input. With regions from the initial model, the number of missed hands on ACE-Ego-Hand rises from 1,894 to 13,737 and the error from 49.98 to 52.85\,mm; with regions from the current model, the result is similar (\cref{tab:supp_sam}). The effect is larger on ViDiHand, whose released model misses more hands: the error rises from 62.18 to 84.65\,mm. We therefore keep the recovery of missed hands in the full method; it matters most for models that miss many hands.

\subsection{Adding supervised 2D keypoints}
\label{sec:supp_kp2d}

CriticHand uses no hand annotation. A natural extension is to add 2D keypoints from an off-the-shelf detector (RTMPose~\cite{jiang2023rtmpose}); since the detector is trained on annotated keypoints, this is no longer annotation-free, and we report it separately (\cref{tab:supp_kp2d}). The added loss (kp2d) reprojects the predicted joints onto the detected keypoints. Added to the full method with weight 0.15, it lowers the 2D error from 9.14 to 8.35\,px and the PA error from 8.84 to 8.58\,mm, while the camera-space error stays on par (50.39 vs.\ 50.08\,mm). With weight 1.0 it is about seven times larger than $\Lfm$ and dominates: the result is close to kp2d without the critic (2D error 8.19 vs.\ 8.17\,px, camera-space error 54.27 vs.\ 54.90\,mm), and both have a higher camera-space error than CriticHand alone (50.08\,mm). The critic thus remains what corrects absolute depth, and 2D keypoints, where available, further improve 2D alignment and articulation. All keypoint variants are better than replacing the critic with 2D masks (ablation (c)).

\begin{table}[t]
\centering
\caption{\textbf{Adding supervised 2D keypoints} (ACE-Ego-Hand, 1\,h, means over the three target domains). kp2d: reprojection loss to RTMPose keypoints, with bone-direction, rotation-smoothness and shape-consistency terms. kp2d\,+\,$\mathcal{L}_{\mathrm{depth}}$\,+\,$\mathcal{L}_{\mathrm{att}}$/$\mathcal{L}_{\mathrm{pres}}$: no critic, i.e., a 2D detector plus the monocular depth prior. CriticHand\,+\,kp2d: added to the full method with the given weight. Errors in mm, 2D error in px, jitter in mm/frame$^2$; lower is better except F1.}
\label{tab:supp_kp2d}
\scriptsize
\setlength{\tabcolsep}{1.5pt}
\begin{tabularx}{\linewidth}{@{}l*{7}{>{\centering\arraybackslash}X}@{}}
\toprule
Variant & F1 & 2D$^{*}$ & \mbox{MPJPE$^{*}$} & Root & \mbox{W.-a.$^{*}$} & PA$^{*}$ & Jitter \\
\midrule
Full (CriticHand) & 0.998 & 9.14 & 50.08 & 39.73 & 20.12 & 8.84 & 1.79 \\
(c) 2D masks, no critic & 0.998 & 10.40 & 57.25 & 41.01 & 29.05 & 9.80 & 1.90 \\
\shortstack[l]{kp2d + $\mathcal{L}_{\mathrm{depth}}$\\ + $\mathcal{L}_{\mathrm{att}}$/$\mathcal{L}_{\mathrm{pres}}$} & 0.999 & 8.17 & 54.90 & 45.64 & 20.09 & 8.56 & 1.91 \\
CriticHand + kp2d ($\times$1.0) & 0.999 & 8.19 & 54.27 & 44.94 & 20.15 & 8.55 & 1.91 \\
CriticHand + kp2d ($\times$0.15) & 0.999 & 8.35 & 50.39 & 41.06 & 19.96 & 8.58 & 1.82 \\
\bottomrule
\end{tabularx}
\end{table}

\section{Method details}
\label{sec:supp_method}

\subsection{Masks at a glance}
\label{sec:supp_masks}

\begin{figure*}[t]
\centering
\includegraphics[width=\textwidth]{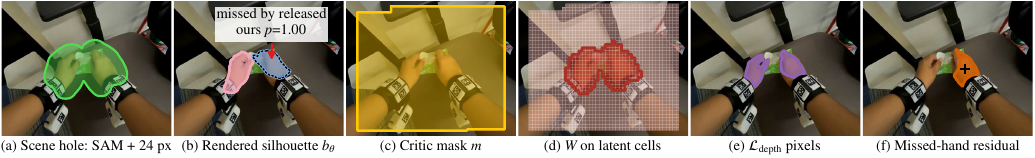}
\caption{\textbf{Masks} of \cref{tab:supp_masks} on one frame.}
\label{fig:supp_masks}
\end{figure*}

\begin{figure*}[t]
\centering
\includegraphics[width=\textwidth,height=0.95\textheight,keepaspectratio]{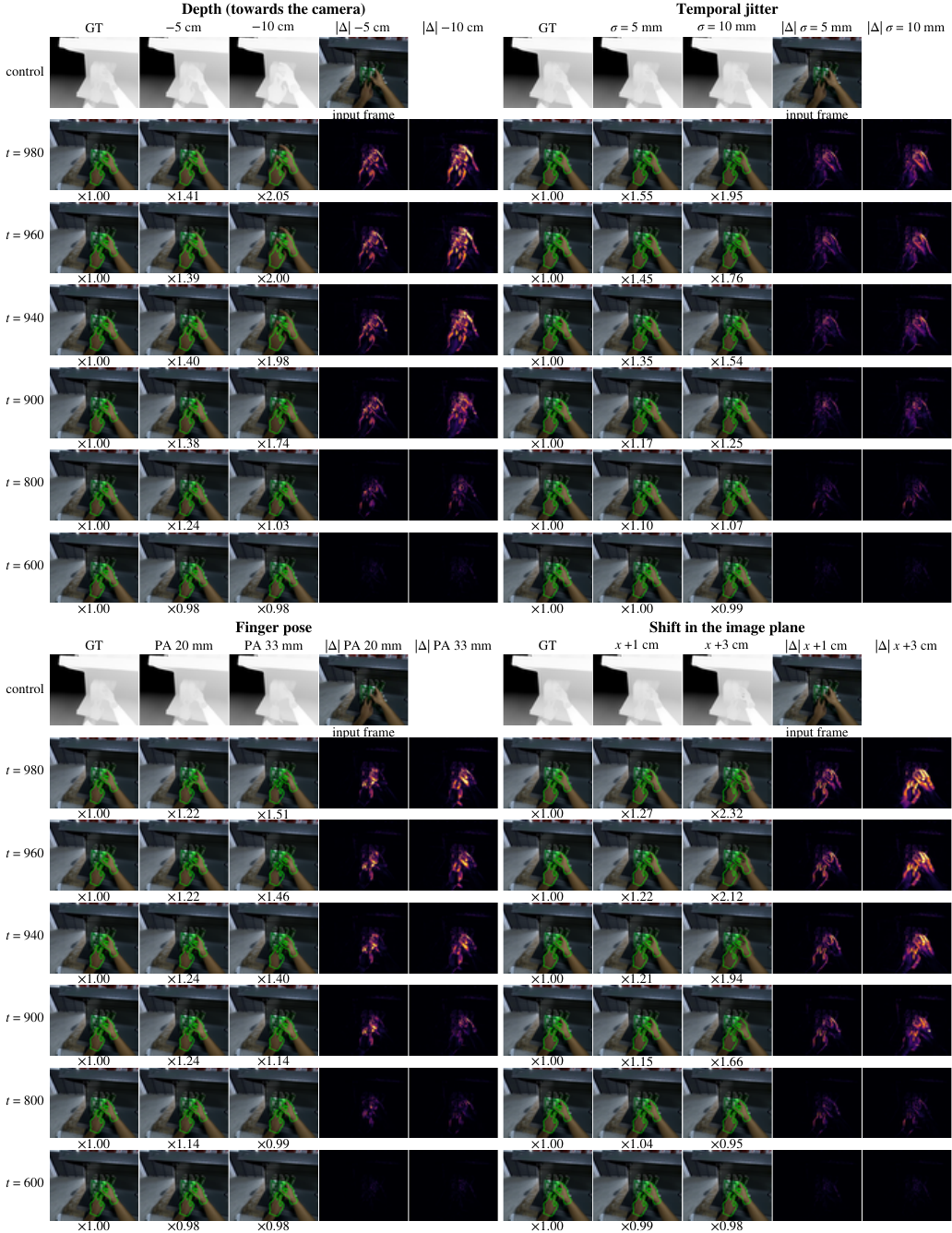}
\caption{\textbf{One clip from low to high noise} (perturbations as in \cref{fig:supp_perturb}). Rows: controls and input, then $t = 980$ to 600; columns: $\hat{x}_0$ under the ground-truth and perturbed controls, and their difference. At $t \geq 900$ the prediction follows the control and the difference concentrates on the hands ($\Lfm$ ratios 1.14--2.32); at $t \leq 800$ it fades (0.98--1.00 at $t = 600$).}
\label{fig:supp_noise}
\end{figure*}

\begin{figure*}[t]
\centering
\includegraphics[width=\textwidth]{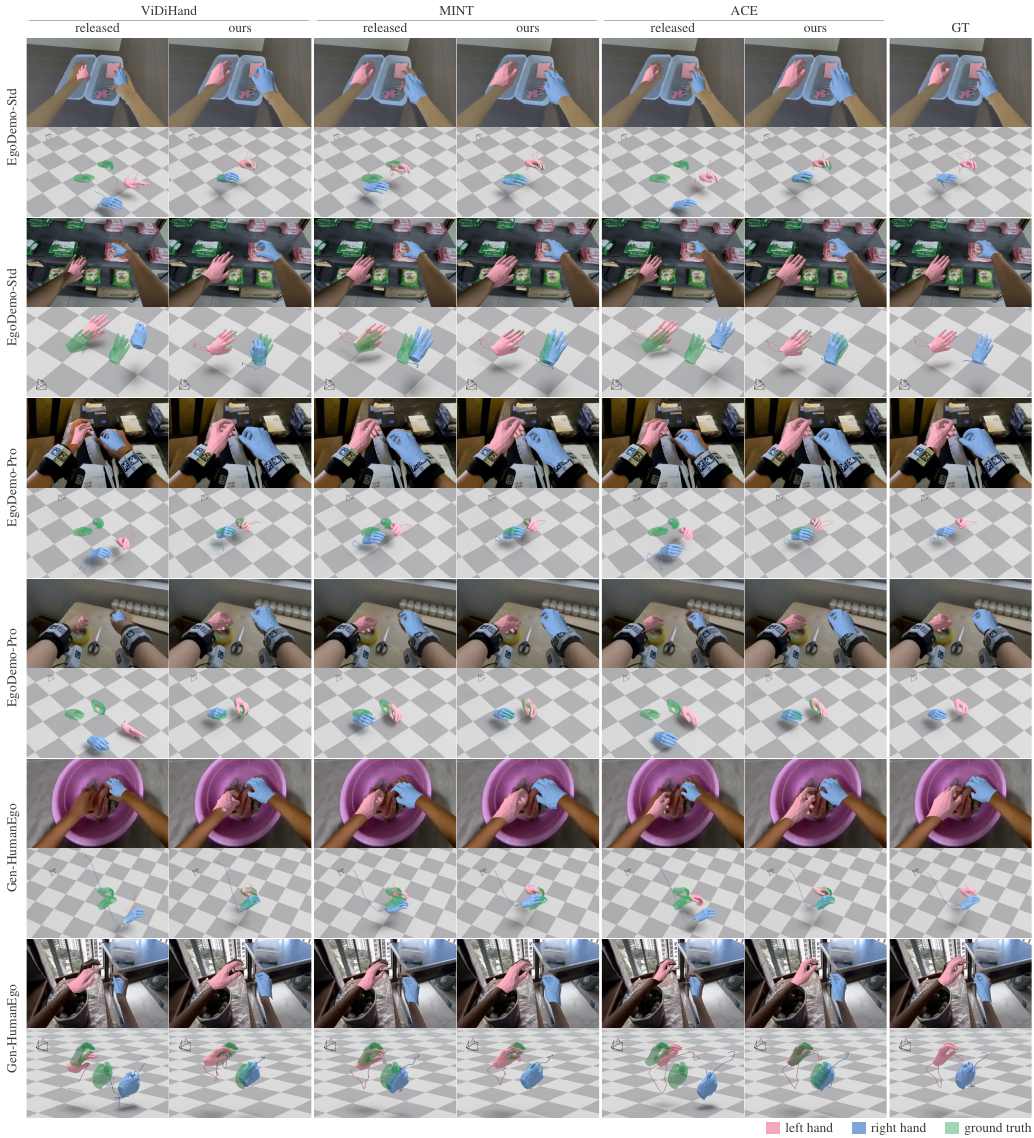}
\caption{\textbf{Label-free adaptation, more examples} (layout of Fig.~4 of the main paper; two further test clips per target domain). $^{\dagger}$Unseen during adaptation.}
\label{fig:supp_qual}
\end{figure*}

CriticHand uses several masks (\cref{tab:supp_masks}, \cref{fig:supp_masks}). All masks that decide where the critic looks or what it is compared against come from SAM on the input frames and are fixed per clip; only the rendered coverage mask $b_\theta$ and the depth-loss region follow the prediction. Fixing the masks closes a shortcut: if they followed the predicted hand, the hand model could lower $\Lfm$ without improving its prediction, by moving the mesh off the real hand to expose the real hand to the critic (Sec.~3.4 of the main paper). \Cref{sec:supp_sam} compares fixed masks with masks that follow the prediction.

\begin{table*}[t]
\centering
\caption{\textbf{Masks used by CriticHand.}}
\label{tab:supp_masks}
\footnotesize
\setlength{\tabcolsep}{3pt}
\begin{tabularx}{\textwidth}{l l >{\raggedright\arraybackslash\hsize=1.3\hsize}X c >{\raggedright\arraybackslash\hsize=0.7\hsize}X}
\toprule
Mask & Sec. & Shape & Fixed & Use \\
\midrule
SAM hand mask & 3.2 & hand silhouette dilated by ${\sim}$24\,px & \checkmark & removes real hands from the DA3 depth before inpainting $\tilde{D}$ \\
$b_\theta$ & 3.2 & binary silhouette of the rendered hands & -- & composites hand depth over $\tilde{D}$ \\
$m$ & 3.3 & union of enlarged SAM hand boxes; first frame unmasked & \checkmark & hides real hands from the visual conditioning \\
Hand cells of $W$ & 3.3 & SAM silhouette dilated by ${\sim}$15\,px, $\cap\, m$, on latent cells & \checkmark & weight 1; rest of $m$: 0.2; outside: 0 \\
Depth-loss region & 3.5 & rendered mesh $\cap$ SAM eroded by 3\,px & -- & pixels of the L1 depth loss \\
Missed-hand residual & 3.5 & SAM components minus initial-model silhouettes dilated by ${\sim}$40\,px & \checkmark & target region of $\mathcal{L}_{\mathrm{att}}$ \\
\bottomrule
\end{tabularx}
\end{table*}

\subsection{Scene depth}
\label{sec:supp_depth}

\paragraph{Model.} We use Depth Anything 3~\cite{lin2025depth} (DA3, nested giant--large, release 1.1) with the dataset intrinsics $K$, run jointly on the 81 frames of a clip. Its output is metric z-depth, used as is, without scale alignment.

\paragraph{Hand-free scene depth.} Pixels inside the dilated SAM hand mask are removed and filled by Telea inpainting~\cite{telea2004image} in inverse depth, using only background pixels as sources, so the hole is not filled from the forearm.

\paragraph{Why not ZoeDepth.} The depth annotator released with Wan2.2-Fun-Control is ZoeDepth~\cite{bhat2023zoedepth} with per-frame $p_2$\,/\,$p_{85}$ normalization; our control video follows this format, except that the thresholds are fixed per clip (\cref{sec:supp_control}). ZoeDepth, however, takes no camera intrinsics, so its metric scale is unreliable on close-range egocentric video. Since the rendered hand depth $d_\theta$ is metric, the scene depth must share its scale; with ZoeDepth this scale would have to come from the released model's hand depth, which would pass that model's depth error into the control video. DA3 takes $K$ and is used without rescaling.

\paragraph{Alternative.} We also tried MoGe-3~\cite{kong2026moge}. Its depth is more accurate on hand pixels of the labeled datasets (error 62.9 vs.\ 78.5\,mm), but training with it gives only a slightly lower camera-space error (48.95 vs.\ 50.08\,mm) at about twice the cost (\cref{tab:supp_moge}), so we keep DA3.

\begin{table}[t]
\centering
\caption{\textbf{Scene depth from DA3 or MoGe-3}, otherwise the final recipe (ACE-Ego-Hand, 1\,h label-free). Time and peak memory: depth estimation for one 81-frame clip on one H200. Means over the three target domains; errors in mm, 2D error in px.}
\label{tab:supp_moge}
\scriptsize
\setlength{\tabcolsep}{1pt}
\begin{tabularx}{\linewidth}{@{}l*{9}{>{\centering\arraybackslash}X}@{}}
\toprule
Depth & s/clip & GB & F1 & 2D$^{*}$ & \mbox{MPJPE$^{*}$} & Root & \mbox{W.-a.$^{*}$} & PA$^{*}$ & Jitter \\
\midrule
\rowcolor{oursbg} DA3 & 4.18 & 17.6 & 0.998 & 9.14 & 50.08 & 39.73 & 20.12 & 8.84 & 1.79 \\
MoGe-3 & 8.05 & 24.9 & 0.998 & 9.16 & 48.95 & 39.09 & 20.08 & 8.94 & 1.77 \\
\bottomrule
\end{tabularx}
\end{table}

\subsection{Control video}
\label{sec:supp_control}

\paragraph{Interpolated depth.} $d_\theta$ is the interpolated camera-space $z$ of the mesh, rasterized with linear rather than perspective-correct interpolation; at hand scale the difference is below 0.5\,mm.

\paragraph{Visibility.} Hands that are not drawn (\cref{sec:supp_gating}) are moved far in front of the camera, so they are not rasterized. The grayscale depth image is replicated to three channels, as in the model's depth-control format.

\paragraph{Fixed thresholds.} The normalization thresholds $p_2$ and $p_{85}$ are fixed per clip. With per-frame normalization, the hand, often the nearest object, changes the range and thus the gray values of the whole frame; with the range detached, the depth gradient agreed in sign with finite differences only 33\% of the time. Thresholds fixed per clip do not change with the hand's position. Hand pixels nearer than $p_2$ or farther than $p_{85}$ saturate and receive no depth gradient.

\paragraph{Composite, then antialias.} The rendered hand depth replaces the scene depth inside $b_\theta$, and the antialiasing of nvdiffrast~\cite{Laine2020diffrast} then gives the silhouette pixels gradients with respect to the vertices.

\subsection{Critic}
\label{sec:supp_critic}

\paragraph{Prompt} (shared by all experiments, including Ego4D): ``First-person video from a head-mounted camera. A person's two bare hands work at a table, picking up and manipulating small objects. Realistic indoor scene, natural lighting, natural skin tone, steady camera, sharp details.'' No reference image, no CLIP~\cite{radford2021learning} image features, no classifier-free guidance and no negative prompt.

\paragraph{Weights.} Wan2.2-Fun-A14B-Control, high-noise expert only (14.29B parameters), in bf16, all weights frozen, gradient checkpointing on all 40 blocks. The T5~\cite{raffel2020exploring} text encoder runs once to encode the prompt and is then removed from GPU memory; since the prompt is fixed, this text embedding is reused throughout training.

\paragraph{Timesteps.} Scheduler shift 5; $t$ is sampled uniformly from the scheduler timesteps in $[940, 1000]$, one $t$ and one noise sample per clip and update. This range lies entirely above $t = 900$, where Wan2.2 switches from its high-noise to its low-noise expert.

\paragraph{Mask $m$.} In each frame, the bounding boxes of the (at most two) largest SAM hand regions are enlarged by $0.8 \cdot \max(w, h) + 32$\,px on every side, merged and clipped to the image.

\paragraph{Weight map $W$.} A latent cell covers $8 \times 8$ pixels and 4 frames. Cells that overlap the slightly dilated SAM silhouette inside $m$ get weight 1, other cells of $m$ get 0.2, and all others, as well as the first latent frame, 0. Hand cells are about 16\% of the cells in $m$ but carry about half of the weight; the context cells keep a small weight so that the surrounding objects, table and arm, which tell the critic about hand size and distance, still contribute.

\paragraph{Exact backpropagation through the VAE.} Encoding the 81-frame control video with gradients in one pass does not fit on one GPU together with the critic. We encode in temporal chunks and backpropagate chunk by chunk, keeping the gradients of the causal cache between chunks, so the gradient is exact. This cost depends only on the length and resolution of the control video, so all three hand models use the same chunked backpropagation.

\subsection{Losses}
\label{sec:supp_losses}

\paragraph{$\Ldepth$.} L1 between $d_\theta$ and the DA3 depth, in meters, over pixels covered by both the rendered mesh and the slightly eroded SAM mask. $\Ldepth$ trades a little image alignment for metric depth: without it (ablation (e), \cref{tab:supp_tab3_domains}), the 2D error is slightly lower (8.98 vs.\ 9.14\,px), but the root-depth error is much higher (55.27 vs.\ 39.73\,mm). 

\paragraph{Missed hands.} A residual region is a SAM region that remains after removing the initial model's (dilated) hand silhouettes; a missed hand is assigned the largest residual region on its side (relative to the other hand, or to the image center). $\Latt$ pulls the centroid of its soft rendered silhouette toward the centroid of that region (the silhouette centroid is used because the mean of the mesh vertices is biased toward the fingers), and $\Lpres$, a binary cross-entropy, pushes its existence probability toward 1.

\paragraph{$\Lgt$ (joint setting).} $10\,\times$ L1 on camera-space joints $+\ 10\,\times$ L1 on wrist-relative joints $+$ pixel reprojection error$/100$ $+$ existence BCE; the per-coordinate error is capped at 0.5\,m and the reprojection error at 100\,px. For ACE-Ego-Hand, its direct joint head is supervised in the same way.

\paragraph{Joint weighting.} Every micro-step loss is divided by the number of accumulated micro-steps (24 in the joint setting, 12 in the label-free setting), which gives the factor $1/2$ in Eq.~(6) of the main paper.

\subsection{Hand gating}
\label{sec:supp_gating}
A hand is drawn into the control video if the initial model (the frozen released weights) predicts it with existence above 0.5, or if it is matched to a missed-hand region (\cref{sec:supp_losses}). 
Gating by the model being trained could let it lower $\Lfm$ by switching hands off; we do not observe this in practice (\cref{sec:supp_sam}), but keep the gating fixed as a safeguard. Drawing both hands regardless would add hands that are not in the video. The cost is that false detections of the initial model stay drawn throughout training (\cref{sec:supp_limitations}). Missed-hand matching is most frequent for ViDiHand (17.8\% of hand slots, vs.\ below 0.1\% for the other two models), but the missed-hand module also helps ACE-Ego-Hand (\cref{sec:supp_sam}).

\subsection{Implementation}
\label{sec:supp_impl}

\paragraph{Optimization.} AdamW~\cite{loshchilov2019adamw} with weight decay 0, constant learning rate $3 \times 10^{-6}$, gradient-norm clipping at 1.0, 400 updates of 12 unlabeled clips (plus 12 labeled clips in the joint setting). We report the final checkpoint; no checkpoint selection is done.

\paragraph{Trainable parts.} The trainable part of each hand model is listed in \cref{tab:supp_cost}: the projector of ACE-Ego-Hand (20.3M parameters; the 5B video backbone and the raymap head are frozen), the hand and presence heads of MINT (6.98M; the 0.9B aggregator and the camera head are frozen) and the projection head of ViDiHand (37.3M; the 1.3B VACE~\cite{jiang2025vace} backbone is frozen).

\paragraph{Translation.} Each hand model recovers its translation with its own decoder under the dataset intrinsics (depth from the network, in-plane translation by least squares); for MINT, which predicts its own intrinsics, we re-solve the wrist position under the dataset intrinsics. For ACE-Ego-Hand we read joints from the MANO mesh rather than from its direct joint head, because the MANO joints are much more accurate on Gen-HumanEgo (2D error 13.0\,px from the MANO mesh vs.\ 45.1\,px from the joint head).

\paragraph{Compute.} All runs use one NVIDIA H200 (141\,GB). One run takes about one GPU-day, with a peak memory of 84--96\,GB (\cref{tab:supp_cost}).

\begin{table*}[t]
\centering
\scriptsize
\setlength{\tabcolsep}{3pt}
\caption{\textbf{Trainable parts and cost} of one 400-update run on one NVIDIA H200 (141\,GB): total time (including 9 held-out validations of about 5\,min each), peak GPU memory and time per update. Right: mean time (s) of the stages of one critic micro-step (one 81-frame clip): hand-model forward, mesh rendering, VAE encoding, critic forward and backward, and VAE backward; joint runs add 12 cheaper GT micro-steps per update.}
\label{tab:supp_cost}
\begin{tabular}{lccc|cccccc}
\toprule
Training & Total (h) & Peak mem. (GB) & s / update & Hand model & Render & VAE enc. & Critic fwd & Critic bwd & VAE bwd \\
\midrule
\multicolumn{10}{l}{\textit{ACE-Ego-Hand}: trainable projector, 20.3M parameters} \\
\quad label-free & 23.7 & 84.0 & 213 & 0.06 & 0.03 & 0.73 & 3.05 & 9.39 & 2.20 \\
\quad joint & 26.9 & 96.2 & 242 & 0.06 & 0.03 & 0.72 & 3.03 & 9.66 & 2.18 \\
\midrule
\multicolumn{10}{l}{\textit{MINT}: trainable hand and presence heads, 6.98M parameters} \\
\quad label-free & 26.6 & 90.7 & 240 & 2.03 & 0.03 & 0.73 & 3.02 & 9.29 & 2.20 \\
\quad joint & 29.6 & 90.8 & 267 & 2.04 & 0.03 & 0.71 & 3.01 & 9.27 & 2.18 \\
\midrule
\multicolumn{10}{l}{\textit{ViDiHand}: trainable projection head, 37.3M parameters} \\
\quad label-free & 23.7 & 84.8 & 214 & 0.03 & 0.03 & 0.74 & 3.06 & 9.46 & 2.21 \\
\quad joint & 33.1 & 84.8 & 298 & 0.09 & 0.13 & 1.03 & 4.25 & 13.23 & 3.11 \\
\bottomrule
\end{tabular}
\end{table*}

\section{Data and evaluation}
\label{sec:supp_data}

\subsection{Datasets and splits}
\label{sec:supp_splits}

All datasets are filtered for annotation quality before splitting: frames with inaccurate hand annotations are removed, and a few whole segments are dropped (\eg, HOT3D segments that are entirely blurred for privacy). Splits are fixed and identical for all methods; training and test sets share no clip, source segment or recording. Variable-length segments are cut into 81-frame clips; at test time each clip is predicted independently, the predictions are stitched in temporal order and every segment is evaluated as a whole. \Cref{tab:supp_data} lists the target-domain test sets and the labeled pool.

\paragraph{Unlabeled training video.} One hour of EgoDemo (1,345 clips, 619 Std and 726 Pro), sampled at random from the 26.1\,h EgoDemo training pool, which is split by recording. Clips shorter than 81 frames are padded, and padded frames are excluded from all losses.

\paragraph{Labeled training data (joint setting).} The pool contains all 18,056 training clips (12.83\,h) of the four labeled datasets. With 400 updates of 12 clips, a run uses the first 4,800 clips (3.5\,h) of a fixed random permutation of this pool; GT only and the joint setting use the same clips in the same order. All settings run 400 updates so that they are compared at the same training budget, which is why only 3.5\,h of the pool are used. Longer joint training is reported in \cref{sec:supp_scale}.

\begin{table}[t]
\centering
\caption{\textbf{Data.} Top: target-domain test sets. Bottom: labeled pool and the 3.5\,h used in the joint setting (first 4{,}800 clips of a random permutation).}
\label{tab:supp_data}
\footnotesize
\setlength{\tabcolsep}{3pt}
\resizebox{\linewidth}{!}{%
\begin{tabular}{l r r r c}
\toprule
Target domain (test) & Segments & Clips & Hours & Resolution \\
\midrule
EgoDemo-Std & 80 & 1{,}968 & 1.45 & $608\times480$ \\
EgoDemo-Pro & 184 & 2{,}523 & 1.81 & $608\times480$ \\
Gen-HumanEgo & 42 & 1{,}389 & 1.02 & $576\times480$ \\
Total & 306 & 5{,}880 & 4.29 & \\
\midrule
Labeled (training) & Pool clips & Pool hours & Clips used & Resolution \\
\midrule
OakInk2~\cite{zhan2024oakink2} & 9{,}652 & 6.94 & 2{,}570 & $832\times480$ \\
HOT3D & 4{,}779 & 3.36 & 1{,}260 & $480\times480$ \\
ARCTIC & 2{,}513 & 1.78 & 690 & $672\times480$ \\
H2O & 1{,}112 & 0.77 & 280 & $832\times480$ \\
\bottomrule
\end{tabular}}
\end{table}

\subsection{Cameras}
\label{sec:supp_cameras}

Every dataset is used with its own intrinsics, treated as a pinhole camera. Ego4D provides no intrinsics; we use a pinhole $K$ estimated by DA3 (its fisheye distortion is not modeled).

\subsection{Ego4D}
\label{sec:supp_ego4d}

We adapt ACE-Ego-Hand on 34 Ego4D videos (1.21\,h) for 400 updates with the hyper-parameters of the main experiments, and show results on 8 held-out videos (392 clips). Ego4D has no 3D hand annotations, so we report no metrics.

\subsection{Metrics}
\label{sec:supp_metrics}

\paragraph{Matching.} Only predicted hands with existence above 0.5 take part. Each hand is represented by the axis-aligned box of its 21 projected joints; the width and height of ground-truth boxes are enlarged by 10\% (5\% on each side). A prediction is assigned to the ground-truth hand with the highest score IoU $+\ 0.5 \cdot [\text{same side}]$; it is a true positive if the IoU is positive and the sides agree, otherwise a false positive.

\paragraph{Missed hands.} A ground-truth hand with at least one joint inside the image that is not matched counts as missed. For MPJPE$^{*}$, wrist-aligned MPJPE$^{*}$ and 2D error$^{*}$, it is replaced by the mean MANO hand (mean pose, zero shape, identity rotation; mirrored for the left hand) whose wrist lies on the ray through the image center $(W/2, H/2)$ at camera depth $z = 0.5$\,m. Its 2D error is capped at the image diagonal. For PA-MPJPE$^{*}$, a missed hand counts as the RMS radius of its ground-truth joints about their centroid.

\paragraph{F1.} Counted per frame and per hand side, summed over the whole domain: TP as above, FP = an unmatched prediction with existence above 0.5 and at least one joint in the image, FN = a ground-truth hand in the image without a TP. Missed-hand placeholders do not affect F1.

\paragraph{Root depth.} $|z_{\mathrm{pred}} - z_{\mathrm{GT}}|$ of the wrist, in mm, on true positives only.

\paragraph{Jitter.} Mean norm of the second difference of the predicted camera-space joints, in mm/frame$^2$ (not scaled by frame rate), over hands that are true positives in three consecutive frames. It measures smoothness of the prediction, not accuracy.

\paragraph{Aggregation and comparability.} Within a domain, all segments are pooled and the metric is computed once. Main-paper numbers are the unweighted mean over the three target domains (and over the four labeled datasets in Tab.~2). Because of these metric definitions and our data filtering and splits, the numbers we report may differ from those reported in other papers.

\begin{table}[t]
\centering
\caption{\textbf{Notation} and the section of the main paper where each symbol is introduced.}
\label{tab:supp_notation}
\footnotesize
\setlength{\tabcolsep}{3pt}
\begin{tabularx}{\linewidth}{@{}l >{\raggedright\arraybackslash}X r@{}}
\toprule
Symbol & Meaning & Sec. \\
\midrule
$x$, $T$, $i$ & input clip, number of frames (81), frame index & 3.1 \\
$h$ & hand side, $\{L, R\}$ & 3.1 \\
$K$ & camera intrinsics & 3.1 \\
$f_\theta$, $\theta$ & hand reconstruction model and its trainable parameters & 3.1 \\
$\phi$, $\beta$, $\tau$, $e$ & MANO pose, shape, camera-space translation, existence probability & 3.1 \\
$\mathcal{M}$, $V$ & MANO layer, camera-space mesh vertices & 3.1 \\
\midrule
$D$, $\tilde{D}$ & DA3 metric depth, hand-free scene depth & 3.2 \\
$d_\theta$, $b_\theta$ & rendered camera-space hand depth, binary coverage mask & 3.2 \\
$N$, $\delta$, $p_2$, $p_{85}$ & depth-to-grayscale map, its argument, 2nd and 85th percentiles of the input depth & 3.2 \\
$\mathcal{A}$ & nvdiffrast antialiasing & 3.2 \\
$c_\theta$ & control video & 3.2 \\
\midrule
$m$ & critic mask (enlarged SAM hand boxes) & 3.3 \\
$E$ & VAE encoder & 3.3 \\
$z_0$, $z_t$, $t$, $\sigma_t$, $\epsilon$ & clip latent, noisy latent, timestep, noise level, noise & 3.3 \\
$v_\psi$, $\hat{v}$ & frozen critic, its predicted velocity & 3.3 \\
$W$ & weight map of $\mathcal{L}_{\mathrm{FM}}$ & 3.3 \\
$\hat{x}_0$ & decoded one-step prediction (visualization only) & 3.3 \\
\midrule
$\mathcal{L}_{\mathrm{FM}}$ & critic loss & 3.3 \\
$\mathcal{L}_{\mathrm{depth}}$, $\mathcal{L}_{\mathrm{att}}$, $\mathcal{L}_{\mathrm{pres}}$, $\mathcal{L}_{\mathrm{GT}}$ & other loss terms & 3.5 \\
$\lambda_d$, $\lambda_a$, $\lambda_p$, $\lambda_{\mathrm{GT}}$ & loss weights & 3.5 \\
$\mathcal{U}$, $\mathcal{S}$ & unlabeled and labeled clips in the joint setting & 3.5 \\
\bottomrule
\end{tabularx}
\end{table}

\section{Limitations}
\label{sec:supp_limitations}

\paragraph{Training cost.} The 14B critic makes one run take about one GPU-day (\cref{sec:supp_impl}); it is used only during training, so during inference the adapted model runs at the same cost as the released one.

\paragraph{Absolute depth relies on the monocular prior.} The critic judges hands relative to the scene; absolute scale comes from DA3 through the scene depth and $\Ldepth$, and inherits its errors. On Gen-HumanEgo, the adapted ACE-Ego-Hand still places hands too far (median signed wrist-depth bias 57.7\,mm), possibly because monocular depth is biased on its wide-angle camera.

\paragraph{Hand presence relies on the initial model.} $\Lpres$ only raises existence probabilities, so on videos with few hands and many spurious SAM regions, such as Ego4D, extra hands can appear. A possible improvement is to let the critic decide: compare $\Lfm$ with and without a hand drawn, treat hands whose presence consistently raises $\Lfm$ as false detections, and lower their existence probability accordingly.

\paragraph{Crop-based models.} We also tried WiLoR, which crops each hand with its own YOLO hand detector and predicts the hand and its translation relative to the crop. Adaptation helped only moderately, lowering the target-domain camera-space error from 53.7 to 50.4\,mm; this may be related to its reliance on the detector, which we did not analyze further.

\paragraph{Masks and depth from foundation models.} SAM and DA3 errors, for example under heavy occlusion by objects, propagate into the masks, the scene depth and the depth loss, although our dilation of the SAM masks (by about 15--40\,px, \cref{tab:supp_masks}) and erosion of the depth-loss region (by 3\,px) mitigate errors at the mask boundary. The masks can also be taken from the predicted hands with similar accuracy (\cref{sec:supp_sam}), but recovering missed hands still relies on SAM.

\section{Notation and demo video}
\label{sec:supp_notation}

\subsection{Notation}
\Cref{tab:supp_notation} lists the symbols of the main paper.

\subsection{Demo video}
The demo video on our \href{https://zhexinliang.github.io/CriticHand_page/}{project page} (about 2\,min, captions only, with background music) follows the argument of the paper: released models misplacing hands on a new domain, the pipeline and the reliability of the critic, and results on the three target domains (with baselines on Gen-HumanEgo) and on Ego4D.

\clearpage
\clearpage 

\clearpage 

\begin{table*}[t]
\centering
\caption{\textbf{Joint training, labeled datasets} (all metrics; Tab.~2 of the main paper reports the mean of the four).}
\label{tab:supp_tab2_labeled}
\footnotesize
\setlength{\tabcolsep}{3pt}
\resizebox{\textwidth}{!}{%
\begin{tabular}{ll ccccccc}
\toprule
Model & Training & F1 & 2D error$^{*}$ & MPJPE$^{*}$ & Root depth & Wrist-aligned MPJPE$^{*}$ & PA-MPJPE$^{*}$ & Jitter \\
\midrule
\multicolumn{9}{l}{\textit{ARCTIC}} \\
 & Released & 0.981 & 16.87 & 48.79 & 27.50 & 22.34 & 10.71 & 6.37 \\
 & GT only & 0.945 & 14.60 & 40.51 & 25.05 & 21.18 & 9.73 & 6.62 \\
\multirow{-3}{*}{ViDiHand} & \cellcolor{oursbg}Ours & \cellcolor{oursbg}0.945 & \cellcolor{oursbg}14.77 & \cellcolor{oursbg}39.05 & \cellcolor{oursbg}24.53 & \cellcolor{oursbg}21.25 & \cellcolor{oursbg}9.69 & \cellcolor{oursbg}6.45 \\
 & Released & 0.970 & 28.10 & 87.44 & 54.80 & 31.96 & 11.76 & 14.12 \\
 & GT only & 0.969 & 25.07 & 58.11 & 41.36 & 26.28 & 11.69 & 13.54 \\
\multirow{-3}{*}{MINT} & \cellcolor{oursbg}Ours & \cellcolor{oursbg}0.969 & \cellcolor{oursbg}25.13 & \cellcolor{oursbg}57.99 & \cellcolor{oursbg}42.05 & \cellcolor{oursbg}26.80 & \cellcolor{oursbg}11.70 & \cellcolor{oursbg}13.52 \\
 & Released & 0.995 & 10.33 & 24.11 & 17.68 & 16.46 & 7.80 & 2.98 \\
 & GT only & 0.999 & 9.78 & 25.41 & 14.50 & 16.46 & 7.60 & 3.23 \\
 & \cellcolor{oursbg}Ours ($\lambda_{\mathrm{GT}}{=}1$) & \cellcolor{oursbg}0.999 & \cellcolor{oursbg}9.89 & \cellcolor{oursbg}24.07 & \cellcolor{oursbg}15.08 & \cellcolor{oursbg}16.64 & \cellcolor{oursbg}7.62 & \cellcolor{oursbg}3.22 \\
 & \textcolor{gray}{$\lambda_{\mathrm{GT}}{=}0.3$} & 0.999 & 10.02 & 23.90 & 17.88 & 16.52 & 7.69 & 3.21 \\
\multirow{-5}{*}{ACE-Ego-Hand} & \textcolor{gray}{$\lambda_{\mathrm{GT}}{=}0.1$} & 1.000 & 10.61 & 28.92 & 28.07 & 16.35 & 7.78 & 3.10 \\
\midrule
\multicolumn{9}{l}{\textit{H2O}} \\
 & Released & 0.964 & 22.85 & 70.50 & 53.98 & 21.32 & 9.20 & 5.74 \\
 & GT only & 0.996 & 14.45 & 54.03 & 41.56 & 18.27 & 6.66 & 5.25 \\
\multirow{-3}{*}{ViDiHand} & \cellcolor{oursbg}Ours & \cellcolor{oursbg}0.996 & \cellcolor{oursbg}13.40 & \cellcolor{oursbg}50.43 & \cellcolor{oursbg}38.27 & \cellcolor{oursbg}18.12 & \cellcolor{oursbg}6.63 & \cellcolor{oursbg}5.32 \\
 & Released & 1.000 & 13.51 & 35.74 & 29.44 & 18.23 & 6.87 & 6.86 \\
 & GT only & 1.000 & 12.31 & 46.26 & 45.12 & 16.30 & 7.02 & 6.59 \\
\multirow{-3}{*}{MINT} & \cellcolor{oursbg}Ours & \cellcolor{oursbg}1.000 & \cellcolor{oursbg}12.38 & \cellcolor{oursbg}47.54 & \cellcolor{oursbg}47.17 & \cellcolor{oursbg}16.27 & \cellcolor{oursbg}7.02 & \cellcolor{oursbg}6.57 \\
 & Released & 1.000 & 5.99 & 32.03 & 28.17 & 8.94 & 4.91 & 0.79 \\
 & GT only & 1.000 & 6.15 & 30.92 & 26.65 & 8.92 & 4.93 & 0.81 \\
 & \cellcolor{oursbg}Ours ($\lambda_{\mathrm{GT}}{=}1$) & \cellcolor{oursbg}1.000 & \cellcolor{oursbg}5.86 & \cellcolor{oursbg}24.60 & \cellcolor{oursbg}19.68 & \cellcolor{oursbg}9.14 & \cellcolor{oursbg}4.91 & \cellcolor{oursbg}0.81 \\
 & \textcolor{gray}{$\lambda_{\mathrm{GT}}{=}0.3$} & 1.000 & 5.79 & 19.88 & 15.39 & 9.18 & 4.91 & 0.81 \\
\multirow{-5}{*}{ACE-Ego-Hand} & \textcolor{gray}{$\lambda_{\mathrm{GT}}{=}0.1$} & 1.000 & 5.97 & 18.83 & 15.24 & 9.14 & 4.97 & 0.79 \\
\midrule
\multicolumn{9}{l}{\textit{HOT3D}} \\
 & Released & 0.950 & 22.57 & 146.10 & 88.57 & 31.76 & 13.32 & 8.47 \\
 & GT only & 0.923 & 10.84 & 44.56 & 25.07 & 22.95 & 9.65 & 8.39 \\
\multirow{-3}{*}{ViDiHand} & \cellcolor{oursbg}Ours & \cellcolor{oursbg}0.952 & \cellcolor{oursbg}9.84 & \cellcolor{oursbg}41.49 & \cellcolor{oursbg}23.37 & \cellcolor{oursbg}22.89 & \cellcolor{oursbg}9.45 & \cellcolor{oursbg}8.17 \\
 & Released & 0.975 & 16.23 & 66.81 & 31.57 & 25.36 & 10.11 & 11.57 \\
 & GT only & 0.978 & 13.84 & 62.96 & 35.40 & 22.76 & 9.87 & 11.36 \\
\multirow{-3}{*}{MINT} & \cellcolor{oursbg}Ours & \cellcolor{oursbg}0.978 & \cellcolor{oursbg}13.93 & \cellcolor{oursbg}64.57 & \cellcolor{oursbg}37.66 & \cellcolor{oursbg}22.87 & \cellcolor{oursbg}9.92 & \cellcolor{oursbg}11.31 \\
 & Released & 0.989 & 7.99 & 50.15 & 28.29 & 16.47 & 8.09 & 3.19 \\
 & GT only & 0.997 & 5.68 & 22.01 & 12.68 & 13.08 & 6.63 & 3.46 \\
 & \cellcolor{oursbg}Ours ($\lambda_{\mathrm{GT}}{=}1$) & \cellcolor{oursbg}0.997 & \cellcolor{oursbg}5.74 & \cellcolor{oursbg}21.87 & \cellcolor{oursbg}12.11 & \cellcolor{oursbg}13.19 & \cellcolor{oursbg}6.74 & \cellcolor{oursbg}3.43 \\
 & \textcolor{gray}{$\lambda_{\mathrm{GT}}{=}0.3$} & 0.997 & 5.99 & 23.92 & 13.73 & 13.47 & 6.91 & 3.40 \\
\multirow{-5}{*}{ACE-Ego-Hand} & \textcolor{gray}{$\lambda_{\mathrm{GT}}{=}0.1$} & 0.994 & 6.49 & 29.49 & 17.94 & 14.08 & 7.08 & 3.31 \\
\midrule
\multicolumn{9}{l}{\textit{OakInk2}} \\
 & Released & 0.596 & 163.84 & 184.14 & 56.68 & 78.44 & 33.42 & 6.37 \\
 & GT only & 0.842 & 53.36 & 89.73 & 54.17 & 37.05 & 12.98 & 7.33 \\
\multirow{-3}{*}{ViDiHand} & \cellcolor{oursbg}Ours & \cellcolor{oursbg}0.846 & \cellcolor{oursbg}53.56 & \cellcolor{oursbg}91.48 & \cellcolor{oursbg}55.88 & \cellcolor{oursbg}37.12 & \cellcolor{oursbg}13.01 & \cellcolor{oursbg}7.21 \\
 & Released & 0.970 & 30.84 & 95.03 & 59.14 & 30.29 & 10.44 & 9.07 \\
 & GT only & 0.971 & 23.52 & 62.83 & 40.29 & 25.22 & 10.08 & 8.75 \\
\multirow{-3}{*}{MINT} & \cellcolor{oursbg}Ours & \cellcolor{oursbg}0.971 & \cellcolor{oursbg}23.73 & \cellcolor{oursbg}62.24 & \cellcolor{oursbg}39.66 & \cellcolor{oursbg}25.45 & \cellcolor{oursbg}10.10 & \cellcolor{oursbg}8.73 \\
 & Released & 0.987 & 7.97 & 19.75 & 6.43 & 9.07 & 4.98 & 1.14 \\
 & GT only & 0.998 & 7.11 & 10.92 & 6.90 & 6.37 & 3.82 & 1.30 \\
 & \cellcolor{oursbg}Ours ($\lambda_{\mathrm{GT}}{=}1$) & \cellcolor{oursbg}0.998 & \cellcolor{oursbg}7.20 & \cellcolor{oursbg}11.85 & \cellcolor{oursbg}7.97 & \cellcolor{oursbg}6.40 & \cellcolor{oursbg}3.84 & \cellcolor{oursbg}1.29 \\
 & \textcolor{gray}{$\lambda_{\mathrm{GT}}{=}0.3$} & 0.998 & 7.39 & 13.33 & 9.43 & 6.47 & 3.87 & 1.29 \\
\multirow{-5}{*}{ACE-Ego-Hand} & \textcolor{gray}{$\lambda_{\mathrm{GT}}{=}0.1$} & 0.997 & 7.88 & 15.82 & 11.71 & 6.58 & 3.98 & 1.23 \\
\bottomrule
\end{tabular}}
\end{table*}

\begin{table*}[t]
\centering
\caption{\textbf{Joint training, target domains} (all metrics; Tab.~2 of the main paper reports the mean of the three; $^{\dagger}$unseen during adaptation).}
\label{tab:supp_tab2_target}
\footnotesize
\setlength{\tabcolsep}{3pt}
\resizebox{\textwidth}{!}{%
\begin{tabular}{ll ccccccc}
\toprule
Model & Training & F1 & 2D error$^{*}$ & MPJPE$^{*}$ & Root depth & Wrist-aligned MPJPE$^{*}$ & PA-MPJPE$^{*}$ & Jitter \\
\midrule
\multicolumn{9}{l}{\textit{EgoDemo-Std}} \\
 & Released & 0.923 & 28.49 & 198.96 & 175.32 & 38.46 & 15.72 & 8.73 \\
 & GT only & 0.934 & 23.29 & 141.58 & 120.20 & 30.53 & 12.59 & 9.28 \\
\multirow{-3}{*}{ViDiHand} & \cellcolor{oursbg}Ours & \cellcolor{oursbg}\textbf{0.967} & \cellcolor{oursbg}\textbf{18.00} & \cellcolor{oursbg}\textbf{60.36} & \cellcolor{oursbg}\textbf{42.24} & \cellcolor{oursbg}\textbf{28.83} & \cellcolor{oursbg}\textbf{11.18} & \cellcolor{oursbg}\textbf{8.59} \\
 & Released & 1.000 & 8.19 & 45.69 & 31.95 & 23.92 & 8.51 & 7.56 \\
 & GT only & 1.000 & \textbf{7.34} & 32.40 & \textbf{26.24} & \textbf{20.21} & \textbf{8.32} & 7.50 \\
\multirow{-3}{*}{MINT} & \cellcolor{oursbg}Ours & \cellcolor{oursbg}1.000 & \cellcolor{oursbg}7.40 & \cellcolor{oursbg}\textbf{31.26} & \cellcolor{oursbg}26.29 & \cellcolor{oursbg}20.41 & \cellcolor{oursbg}8.34 & \cellcolor{oursbg}\textbf{7.48} \\
 & Released & 0.999 & 9.14 & 154.35 & 140.72 & 18.44 & \textbf{9.06} & 1.95 \\
 & GT only & 0.999 & 8.75 & 138.20 & 125.89 & \textbf{18.14} & 9.14 & 1.93 \\
 & \cellcolor{oursbg}Ours ($\lambda_{\mathrm{GT}}{=}1$) & \cellcolor{oursbg}0.999 & \cellcolor{oursbg}\textbf{7.46} & \cellcolor{oursbg}\textbf{67.85} & \cellcolor{oursbg}\textbf{59.44} & \cellcolor{oursbg}18.24 & \cellcolor{oursbg}9.18 & \cellcolor{oursbg}\textbf{1.68} \\
 & \textcolor{gray}{$\lambda_{\mathrm{GT}}{=}0.3$} & 0.999 & 7.18 & 40.36 & 33.58 & 18.41 & 9.22 & 1.54 \\
\multirow{-5}{*}{ACE-Ego-Hand} & \textcolor{gray}{$\lambda_{\mathrm{GT}}{=}0.1$} & 0.999 & 7.54 & 33.12 & 27.05 & 18.61 & 9.20 & 1.45 \\
\midrule
\multicolumn{9}{l}{\textit{EgoDemo-Pro}} \\
 & Released & 0.875 & 33.43 & 232.19 & 212.40 & 46.30 & 18.06 & 9.54 \\
 & GT only & 0.917 & 23.49 & 164.31 & 140.94 & 34.03 & 12.95 & 10.73 \\
\multirow{-3}{*}{ViDiHand} & \cellcolor{oursbg}Ours & \cellcolor{oursbg}\textbf{0.977} & \cellcolor{oursbg}\textbf{17.13} & \cellcolor{oursbg}\textbf{67.90} & \cellcolor{oursbg}\textbf{49.18} & \cellcolor{oursbg}\textbf{29.77} & \cellcolor{oursbg}\textbf{10.73} & \cellcolor{oursbg}\textbf{9.53} \\
 & Released & 0.999 & 7.52 & 72.39 & 57.19 & 23.55 & 7.67 & 8.16 \\
 & GT only & 0.999 & \textbf{7.21} & 49.75 & 39.40 & \textbf{20.13} & 7.58 & 8.01 \\
\multirow{-3}{*}{MINT} & \cellcolor{oursbg}Ours & \cellcolor{oursbg}0.999 & \cellcolor{oursbg}7.29 & \cellcolor{oursbg}\textbf{45.26} & \cellcolor{oursbg}\textbf{34.84} & \cellcolor{oursbg}20.31 & \cellcolor{oursbg}7.58 & \cellcolor{oursbg}\textbf{7.98} \\
 & Released & 0.999 & 9.47 & 150.87 & 127.32 & 23.13 & 9.13 & 2.13 \\
 & GT only & 0.999 & 9.33 & 136.18 & 113.64 & 22.45 & \textbf{9.03} & 2.09 \\
 & \cellcolor{oursbg}Ours ($\lambda_{\mathrm{GT}}{=}1$) & \cellcolor{oursbg}\textbf{1.000} & \cellcolor{oursbg}\textbf{8.33} & \cellcolor{oursbg}\textbf{64.98} & \cellcolor{oursbg}\textbf{47.72} & \cellcolor{oursbg}\textbf{22.39} & \cellcolor{oursbg}9.10 & \cellcolor{oursbg}\textbf{1.79} \\
 & \textcolor{gray}{$\lambda_{\mathrm{GT}}{=}0.3$} & 1.000 & 8.44 & 43.83 & 29.73 & 22.00 & 9.16 & 1.67 \\
\multirow{-5}{*}{ACE-Ego-Hand} & \textcolor{gray}{$\lambda_{\mathrm{GT}}{=}0.1$} & 0.999 & 8.67 & 38.92 & 26.24 & 21.58 & 9.09 & 1.60 \\
\midrule
\multicolumn{9}{l}{\textit{Gen-HumanEgo$^{\dagger}$}} \\
 & Released & 0.956 & 23.74 & 274.00 & 224.56 & 36.59 & 11.94 & 9.00 \\
 & GT only & 0.974 & 18.19 & 194.13 & 157.68 & 32.52 & 9.17 & 9.41 \\
\multirow{-3}{*}{ViDiHand} & \cellcolor{oursbg}Ours & \cellcolor{oursbg}\textbf{0.987} & \cellcolor{oursbg}\textbf{15.18} & \cellcolor{oursbg}\textbf{119.34} & \cellcolor{oursbg}\textbf{89.81} & \cellcolor{oursbg}\textbf{31.48} & \cellcolor{oursbg}\textbf{8.50} & \cellcolor{oursbg}\textbf{8.63} \\
 & Released & 0.995 & 11.78 & 52.22 & 30.10 & 22.31 & 7.53 & 8.79 \\
 & GT only & 0.995 & \textbf{9.98} & 41.86 & \textbf{28.98} & \textbf{20.64} & \textbf{7.50} & 8.51 \\
\multirow{-3}{*}{MINT} & \cellcolor{oursbg}Ours & \cellcolor{oursbg}0.995 & \cellcolor{oursbg}10.07 & \cellcolor{oursbg}\textbf{41.43} & \cellcolor{oursbg}29.35 & \cellcolor{oursbg}20.67 & \cellcolor{oursbg}7.51 & \cellcolor{oursbg}\textbf{8.47} \\
 & Released & 0.996 & 12.98 & 219.95 & 186.83 & 21.87 & 8.52 & 3.28 \\
 & GT only & 0.996 & 12.29 & 198.58 & 170.24 & 21.05 & 8.42 & 3.29 \\
 & \cellcolor{oursbg}Ours ($\lambda_{\mathrm{GT}}{=}1$) & \cellcolor{oursbg}\textbf{0.997} & \cellcolor{oursbg}\textbf{11.08} & \cellcolor{oursbg}\textbf{142.69} & \cellcolor{oursbg}\textbf{120.78} & \cellcolor{oursbg}\textbf{20.97} & \cellcolor{oursbg}\textbf{8.26} & \cellcolor{oursbg}\textbf{2.98} \\
 & \textcolor{gray}{$\lambda_{\mathrm{GT}}{=}0.3$} & 0.997 & 10.67 & 116.93 & 98.08 & 20.76 & 8.23 & 2.82 \\
\multirow{-5}{*}{ACE-Ego-Hand} & \textcolor{gray}{$\lambda_{\mathrm{GT}}{=}0.1$} & 0.997 & 10.35 & 100.94 & 85.32 & 20.20 & 8.33 & 2.68 \\
\bottomrule
\end{tabular}}
\end{table*}

\end{document}